\PassOptionsToPackage{table}{xcolor}

\documentclass{article}
\usepackage{iclr2027_conference,times}

\usepackage{amsmath,amsfonts,bm}

\def\eqref#1{equation~\ref{#1}}

\def\1{\bm{1}}

\DeclareMathAlphabet{\mathsfit}{\encodingdefault}{\sfdefault}{m}{sl}
\SetMathAlphabet{\mathsfit}{bold}{\encodingdefault}{\sfdefault}{bx}{n}

\usepackage[utf8]{inputenc}
\usepackage[T1]{fontenc}
\usepackage{CJKutf8}
\newcommand{\zh}[1]{\begin{CJK}{UTF8}{gbsn}#1\end{CJK}}
\usepackage{amsmath,amssymb}
\usepackage{booktabs}
\usepackage{placeins}
\usepackage{float}
\usepackage{graphicx}
\usepackage{microtype}
\usepackage[table]{xcolor}
\usepackage{tikz}
\usetikzlibrary{calc,arrows.meta,positioning}
\definecolor{axisblue}{HTML}{2A78D6}
\definecolor{endorange}{HTML}{EB6834}
\definecolor{inkgrey}{HTML}{52514E}
\usepackage[colorlinks=true,linkcolor=black,citecolor=black,urlcolor=black]{hyperref}
\usepackage{url}
\hypersetup{
  pdftitle={Ordinal Axes in the Geometry of Ordered Categorical Knowledge in LLMs},
  pdfauthor={Marco F. da Silva, Alberto Aleta, Yamir Moreno}
}

\newcommand{\vhat}{\hat{v}}

\title{Ordinal Axes in the Geometry of\\ Ordered Categorical Knowledge in LLMs}

\expandafter\ifx\csname iflatexml\endcsname\relax
  \expandafter\let\csname iflatexml\expandafter\endcsname\csname iffalse\endcsname
\fi

\iflatexml
\author{Marco F.\ da Silva\\
Institute for Biocomputation and Physics of Complex Systems (BIFI), University of Zaragoza, Zaragoza, Spain\\
Department of Theoretical Physics, Faculty of Sciences, University of Zaragoza, Zaragoza, Spain\\
\texttt{marco.fernandez@unizar.es}\\
(Corresponding author)
\and
Alberto Aleta\\
Institute for Biocomputation and Physics of Complex Systems (BIFI), University of Zaragoza, Zaragoza, Spain\\
Department of Theoretical Physics, Faculty of Sciences, University of Zaragoza, Zaragoza, Spain\\
\texttt{aaleta@unizar.es}
\and
Yamir Moreno\\
Institute for Biocomputation and Physics of Complex Systems (BIFI), University of Zaragoza, Zaragoza, Spain\\
Department of Theoretical Physics, Faculty of Sciences, University of Zaragoza, Zaragoza, Spain\\
\texttt{yamir.moreno@gmail.com}}
\else
\author{Marco F.\ da Silva\textsuperscript{1,2}\thanks{Corresponding author: \texttt{marco.fernandez@unizar.es}}, Alberto Aleta\textsuperscript{1,2} \& Yamir Moreno\textsuperscript{1,2}\\
\textsuperscript{1}Institute for Biocomputation and Physics of Complex Systems (BIFI),\\
\phantom{\textsuperscript{1}}University of Zaragoza, Zaragoza, Spain\\
\textsuperscript{2}Department of Theoretical Physics, Faculty of Sciences,\\
\phantom{\textsuperscript{2}}University of Zaragoza, Zaragoza, Spain\\
\texttt{marco.fernandez@unizar.es, aaleta@unizar.es,}\\
\texttt{yamir.moreno@gmail.com}}
\fi

\iclrfinalcopy

\begin{document}
\maketitle

\begin{abstract}
\noindent
Nothing in the word viscount says that it outranks baron, yet language models answer most questions about such ordered categories correctly, even though their order is a convention that cannot be read off the words. Current accounts of concept geometry describe continuous, cyclic and unordered categorical concepts, but not how such orders are represented. We find that ordered categories are organised along an ordinal axis in the residual stream. The axis can be recovered from the activations of the two endpoint categories alone, and it places the held-out intermediate categories in their correct order across several language models and many domains, from ranks and titles to physical scales. We then show that a model uses this axis when it compares two categories. Exchanging their coordinates along this single direction, and nothing else, flips about a third of the decisions it gets right, whereas random directions of the same size flip far fewer. Finally, we show why a trained causal direction outperforms the ordinal axis. A one-dimensional direction trained to flip the comparison has an in-span component aligned with the ordinal axis and an out-of-span component aligned with the answer-logit gradient. Adding this gradient to the ordinal axis recovers much of the trained direction's effect. These results identify a geometric representation of ordered categorical knowledge, read and used by the model, and add ordered categories to the account of concept geometry.
\end{abstract}

\section{Introduction}
\label{sec:intro}

Language models do more than memorize associations from their training data, they can generalize and apply learned knowledge across contexts. They can, for example, answer questions about which educational level is higher, which boxing weight class is heavier, or which planet lies farther out. For some of these concepts, the answers are given away by the words themselves, but many are not. Nothing in the word ``brown'' says that it outranks ``green'' in martial arts, just as nothing in the word ``viscount'' says that it outranks a ``baron''. Yet language models accurately recover these orderings across different contexts despite learning primarily from next-token predictions. We propose that such learned orderings are therefore encoded in the model's internal representations.   

The linear representation hypothesis provides a natural framework for studying this structure \citep{park2023linear}. According to it, higher-level concepts correspond to different directions in activation space. This perspective motivates studying the geometry of the residual stream across layers to understand how such learned orderings are represented. Over the last several years, a partial map has emerged of how concepts are organized in activation space. Continuous quantities such as space and time are linearly decodable \citep{gurnee2024language}. Cyclic concepts such as days and months are represented as circles under PCA projections \citep{engels2025not}. Unordered categorical concepts form simplices, with hierarchy appearing as orthogonality \citep{park2025geometry}. Recent work has also shown that linearly represented numerical quantities support comparison behavior \citep{el2025geometry}. Taken together, these results characterize several important forms of conceptual geometry, but they do not address discrete concepts whose values are ordered, particularly when that ordering is conventional rather than inherent to the concepts themselves.   

In this paper, we bridge this gap by investigating how models represent and use conventionally ordered categorical knowledge. Thus, our contributions are summarized as follows:
\begin{itemize}\itemsep3pt
\item \textbf{A ladder axis estimated from endpoints alone.} We identify an \emph{ordinal axis} for ordered categorical knowledge. For a concept with rungs $r_1 \prec \dots \prec r_n$, we take $\hat{v} \propto c_n - c_1$, using only the activations of the two endpoint categories. With no training and with all intermediate categories held out, we find that these middle rungs project onto $\hat{v}$ in the correct order across several language models and domains.
\item \textbf{Evidence of causal use through coordinate swapping.} We show that models actively use this axis when making comparisons. Exchanging only the two options' scalar coordinates along $\hat{v}$, shifts forced-choice ordering judgments toward the swapped order.
\item \textbf{Alignment with optimized causal directions.} We clarify why a trained one-dimensional direction controls the comparison more strongly than the purely geometric axis. An optimized distributed alignment search (DAS) direction decomposes into a component aligned with the ordinal axis, and an orthogonal component aligned with the gradient of the answer logits. We find the endpoint direction is strongly aligned with this trained direction, reaching a median cosine similarity of 0.59 to 0.65. Adding the answer gradient to the ordinal axis recovers much of the trained direction's causal effect without any training. 
\end{itemize}

\section{Related work}
\label{sec:related}

Research on representation geometry has shown that models encode different semantic and conceptual properties in structured regions of activation space. 

\paragraph{Geometry of Language Model Representations} A growing body of work has studied how conceptual structure is reflected in the geometry of learned representations. Early word-embedding methods showed that semantic relations can correspond to directions and vector differences in embedding spaces \citep{mikolov2013linguistic,pennington2014glove}. As language models became more capable, related linear structure was found for properties such as space and time \citep{gurnee2024language}, numerical attributes \citep{heinzerling2024monotonic}, Othello board states \citep{nanda2023emergent,li2022emergent}, truth values \citep{marks2023geometry}, refusal \citep{arditi2024refusal}, and sentiment \citep{tigges2023linear}. Several of these directions are obtained as the difference between the mean activations of two groups of inputs \citep{marks2023geometry,tigges2023linear,arditi2024refusal}, which is a simple estimator with theoretical support \citep{belrose2023diffinmeans}. Our axis is the simplest case of this construction, built from the two endpoint categories alone.  \citet{park2023linear} formalised this line of work in the Linear Representation Hypothesis (LRH), which relates high-level concepts to directions in activation space. Subsequent work has shown that different concepts can exhibit different geometries, \citet{engels2025not} identify circular representations for cyclic concepts such as days and months, while \citet{park2025geometry} characterise categorical and hierarchical concepts using higher-dimensional geometric structures. Recent work on numerical representations has also recovered one-dimensional, monotonic structure for numerical magnitude, although with non-uniform spacing \citep{alquboj2025number}. Similarly, low-dimensional representations of numerical properties have been shown to support comparison behavior \citep{el2025geometry}. Other studies address orders that the context or the symbol itself provides. \citet{bassi2026geometry} study ordinal variables computed from the context, such as the depth of a bracket or the column of a table, \citet{dai2024binding} find a low-rank subspace for the order in which entities are mentioned in a prompt, and \citet{shah2023numeric} recover a number line from the similarities between the representations of numbers. Taken together, these studies show that the geometry and behavioral use of a representation depend on the structure of the underlying concept. They leave open how models represent ordered categorical concepts, whose order is given neither by the prompt nor by the names of the categories.

\paragraph{Causal Interventions} To probe whether internal representations are causally involved in model behaviour, several lines of work intervene on activations during the forward pass. Early causal mediation approaches intervened on internal model states and measured the effect on downstream behaviour \citep{vig2020investigating,geiger2020neural}. This line of work developed into activation patching, in which activations at selected model components or layers are replaced with corresponding activations from a clean or counterfactual run to identify representations that causally mediate a behaviour \citep{meng2022locating,zhang2024towards,conmy2023towards}. Related work has extended such interventions to learned features and subspaces, allowing causal effects to be localised to particular directions or groups of directions in activation space \citep{makelov2024subspace}. Distributed alignment search (DAS) goes one step further and learns such a subspace by gradient descent, so that interchanging activations along it reproduces the effect of changing a variable of interest \citep{geiger2024das}. A one-dimensional DAS direction trained to control the comparison is the natural reference for the axis we build without training, and we use it as such in Section~\ref{sec:geometry}. Our intervention is closest to activation and subspace patching, but operates at a finer granularity: rather than replacing an entire activation, we exchange only the scalar projections of two activations onto a recovered ordinal direction while leaving their orthogonal components unchanged. Unlike additive steering methods, the value written is taken from another activation produced by the model rather than chosen or amplified externally.

\section{Methodology}
\label{sec:method}
Large language models are typically implemented as decoder-only Transformers, which transform token representations through a sequence of attention and feed-forward blocks. Let $h^{(\ell)}[p] \in \mathbb{R}^D$ be the residual stream activation at token position $p$ and layer $\ell$. Every block adds to it, so
\begin{equation}
    h^{(\ell)} \;=\; h^{(0)} \;+\; \sum_{k \,<\, \ell}\big(\text{the attention and feed-forward contributions at block } k\big).
    \label{eq:residual}
\end{equation}

In this paper, we study this geometry with two complementary techniques. First, we find the ordinal axis from the residual stream at the two endpoints of a ladder. Second, we test whether the model uses this axis by intervening on the corresponding coordinates of two rungs and measuring the effect on the model's output.

\subsection{Ordered ladders and prompts}
\label{sec:ladders}

An ordered category is a set of names with a fixed order, such as the titles of nobility or the ranks of an army. We call such a set a \emph{ladder}, $r_1 \prec r_2 \prec \dots \prec r_n$, and its elements \emph{rungs}. We use 26 ladders with 6 to 20 rungs (all ladders and their rungs are listed in SM~\ref{sec:app_ladders_list}).

To explore the ordinal axis, we use forced-choice questions between two rungs of a ladder, which we refer to as comparison prompts. Each prompt sets a question whose answer is given by the order of the ladder, the two rungs as numbered options, and an instruction to answer with the number of the option. We read the residual stream activation at the rung's last token position and the output logits at the end of the prompt:

\begin{quote}\ttfamily\footnotesize
\begin{tabular}{@{}l@{\hspace{1em}}l@{}}
\multicolumn{2}{@{}l@{}}{Which noble title is higher in precedence?} \\
1. viscount & ~~~~~~~~~~~~~~~~~~~~~~$\longleftarrow$ $h^{(\ell)}[p]$ is read here \\
2. baron    &  \\
\multicolumn{2}{@{}l@{}}{Answer with the slot number only.} \\
Answer: & ~~~~~~~~~~~~~~~~~~~~~~$\longleftarrow$ the answer is read here \\
\end{tabular}
\end{quote}

\noindent The first is used to build the ordinal axis and the second to test the causality of the intervention. The example is Form A, the first of three forms of the prompt, which differ in layout and in the wording of the instruction. The others are described in SM~\ref{sec:app_ladders_list}.

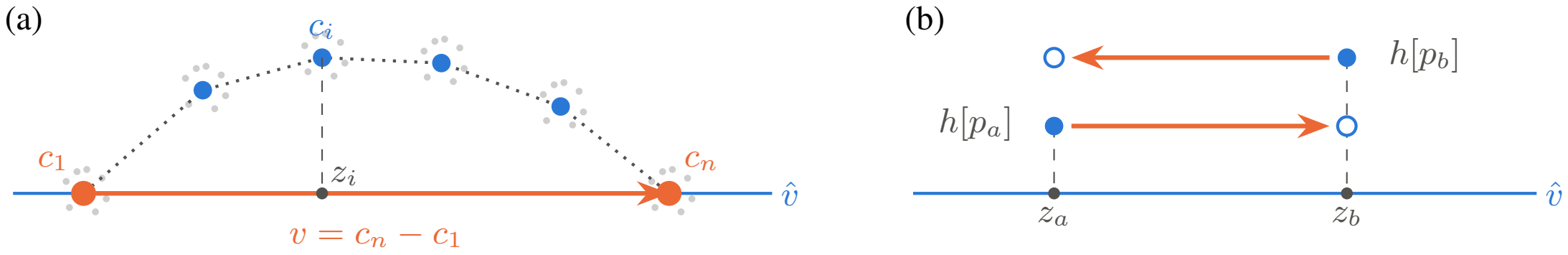
\begin{figure}[t]
\centering
\begin{tikzpicture}[x=1cm,y=1cm,>=Stealth,font=\small]

\begin{scope}
  \coordinate (c1) at (0.5,0);   \coordinate (c6) at (5.9,0);
  \coordinate (c2) at (1.6,0.95); \coordinate (c3) at (2.7,1.25);
  \coordinate (c4) at (3.8,1.20); \coordinate (c5) at (4.9,0.80);

  \draw[axisblue,thick] (-0.15,0) -- (c1);
  \draw[axisblue,thick] (c6) -- (6.85,0) node[right,axisblue,xshift=-0.5mm] {$\vhat$};
  \draw[endorange,very thick,->] (c1) -- (c6);
  \node[endorange,below=1.5mm] at ($(c1)!0.5!(c6)$) {$v = c_n - c_1$};

  \foreach \c in {c1,c2,c3,c4,c5,c6}{
    \foreach \dx/\dy in {0.17/0.14,-0.16/0.11,0.11/-0.17,-0.13/-0.13,0.21/-0.05,-0.06/0.20,0.03/0.22}{
      \fill[inkgrey,opacity=0.28] ($(\c)+(\dx,\dy)$) circle (0.032);}}

  \draw[inkgrey,dotted,thick] (c1) -- (c2) -- (c3) -- (c4) -- (c5) -- (c6);
  \foreach \c in {c2,c3,c4,c5}{\fill[axisblue] (\c) circle (0.085);}
  \fill[endorange] (c1) circle (0.115); \fill[endorange] (c6) circle (0.115);
  \node[endorange] at ($(c1)+(-0.28,0.30)$) {$c_1$};
  \node[endorange] at ($(c6)+(0.30,0.30)$) {$c_n$};
  \node[axisblue,above,yshift=0.5mm] at (c3) {$c_i$};

  \coordinate (f3) at (2.7,0);
  \draw[inkgrey,dashed] (c3) -- (f3);
  \fill[inkgrey] (f3) circle (0.055);
  \node[inkgrey,above right,xshift=-0.5mm,yshift=-0.5mm] at (f3) {$z_i$};

  \node[anchor=north west,font=\small] at (-0.35,1.85) {(a)};
\end{scope}

\begin{scope}[xshift=8.3cm]
  \draw[axisblue,thick] (-0.15,0) -- (5.6,0) node[right,axisblue,xshift=-0.5mm] {$\vhat$};

  \coordinate (A)  at (1.15,0.62);  \coordinate (B)  at (3.85,1.25);
  \coordinate (A2) at (3.85,0.62);  \coordinate (B2) at (1.15,1.25);
  \coordinate (fA) at (1.15,0);     \coordinate (fB) at (3.85,0);

  \draw[inkgrey,dashed] (A) -- (fA);  \draw[inkgrey,dashed] (B) -- (fB);
  \draw[endorange,very thick,->] ($(A)+(0.16,0)$) -- ($(A2)-(0.16,0)$);
  \draw[endorange,very thick,->] ($(B)-(0.16,0)$) -- ($(B2)+(0.16,0)$);

  \fill[axisblue] (A) circle (0.085); \fill[axisblue] (B) circle (0.085);
  \draw[axisblue,thick,fill=white] (A2) circle (0.085);
  \draw[axisblue,thick,fill=white] (B2) circle (0.085);
  \node[inkgrey] at ($(A)+(-0.72,0.02)$) {$h[p_a]$};
  \node[inkgrey] at ($(B)+(0.72,0.02)$) {$h[p_b]$};
  \fill[inkgrey] (fA) circle (0.055); \fill[inkgrey] (fB) circle (0.055);
  \node[inkgrey,below] at (fA) {$z_a$};  \node[inkgrey,below] at (fB) {$z_b$};

  \node[anchor=north west,font=\small] at (-0.35,1.85) {(b)};
\end{scope}

\end{tikzpicture}
\caption{The ordinal axis and the intervention. (a) Each rung is read at its own token over several prompts, and the mean of those activations is its centroid. The direction is the difference between the two endpoint centroids and a rung's coordinate is where its centroid projects onto that direction. (b) In the intervention, the two options are moved parallel to the direction until they have exchanged coordinates. Everything orthogonal to the direction is left as it was, so each option keeps its distance from the axis and only one number changes.}
\label{fig:method}
\end{figure}

\subsection{The ordinal axis}
\label{sec:axis}

Let us define $x^{(\ell)}_{i,t}$ as the residual stream activation of rung $i$ measured in layer $\ell$ for the comparison prompt template $t$. We may decompose the activation as the generic template effect, $\theta_t$, plus the rung's own meaning, $\mu_i$, and a noise term:
\begin{equation}
x^{(\ell)}_{i,t} = \theta^{(\ell)}_t + \mu^{(\ell)}_i + \varepsilon^{(\ell)}_{i,t}
\end{equation}

If $X_i^{(\ell)}$ is the set of activations of rung $i$ in layer $\ell$ when it is the option in slot 1 of a comparison prompt, over the three surface forms and every partner rung (SM~\ref{sec:app_ladders_list}), we obtain the centroid of the rung in layer $\ell$ as:

\begin{equation}
c^{(\ell)}_i =  \frac{1}{|X_{i}^{(\ell)}|}\sum_{x \in X_{i}^{(\ell)}} x = \bar\theta^{(\ell)} + \mu^{(\ell)}_i + \bar\varepsilon^{(\ell)}_i
\label{eq:centroids}
\end{equation}

\noindent and therefore, at the endpoints,
\begin{equation}
v^{(\ell)} = c^{(\ell)}_n - c^{(\ell)}_1 = \big(\mu^{(\ell)}_n - \mu^{(\ell)}_1\big) + \big(\bar\varepsilon^{(\ell)}_n - \bar\varepsilon^{(\ell)}_1\big)
\end{equation}
\noindent Note that the template term $\bar\theta^{(\ell)}$ cancels out because the rungs were averaged over the same template set. Taking slot 1 only means that the activation has not yet seen the partner, so nothing about the comparison enters the centroids (SM~\ref{sec:app_slots}). We then define
\begin{equation}\label{eq:axis}
\vhat^{(\ell)} = \frac{v^{(\ell)}}{\lVert v^{(\ell)} \rVert}.
\end{equation}
\noindent as the \emph{ordinal axis} of the ladder. Only the two endpoint rungs enter its construction. The $n - 2$ middle rungs are held out, so that nothing in the definition forces their projected coordinates
\begin{equation}
z_i^{(\ell)} = \langle c_i^{(\ell)}, \vhat^{(\ell)} \rangle
\label{eq:coord}
\end{equation}
to fall in the right order, or even between those of the endpoints (Figure~\ref{fig:method}a). To test whether these projections follow the true order of the ladder, we use Kendall's $\tau$. The direction is estimated separately at every layer, and we drop the layer index when it is clear from the context.

\subsection{Coordinate swapping}
\label{sec:swap}

The existence of the ordinal axis does not imply that the model uses it for doing comparisons. To find out, using the same comparison prompts, we test whether an intervention that exchanges the coordinate projections of the rungs on $\vhat^{(\ell)}$ modifies the model's answer.

Let $p_a$ and $p_b$ be the token positions of the two options, and call \emph{mirror} the prompt that asks the same question with the two options in the other order, so that in the mirror position $p_a$ holds rung $b$ and position $p_b$ holds rung $a$. At the chosen layer, $z^{(\ell)}_a = \langle h^{(\ell)}[p_a], \vhat^{(\ell)} \rangle$ and $z^{(\ell)}_b = \langle h^{(\ell)}[p_b], \vhat^{(\ell)} \rangle$ are the coordinates of the two options, and $\tilde z^{(\ell)}_a$ and $\tilde z^{(\ell)}_b$ the coordinates at the same two positions of the mirror. The intervention is
\begin{equation}\label{eq:mirror}
h^{(\ell)}[p_a] \leftarrow h^{(\ell)}[p_a] + \big(\tilde z^{(\ell)}_a - z^{(\ell)}_a\big)\, \vhat^{(\ell)},
\qquad
h^{(\ell)}[p_b] \leftarrow h^{(\ell)}[p_b] + \big(\tilde z^{(\ell)}_b - z^{(\ell)}_b\big)\, \vhat^{(\ell)} ,
\end{equation}
applied at the input of one layer, after which the forward pass continues unchanged. Effectively, each option takes the coordinate that the other rung has at the same position, while every component orthogonal to $\vhat^{(\ell)}$ keeps its value, which makes it an interchange intervention \citep{geiger2020neural} restricted to a single direction. The same axis is used at both options, since the directions built from slot 1 and from slot 2 are nearly parallel, with a median cosine of $0.90$ to $0.94$ (SM~\ref{sec:app_slots}). 

We say that the intervention succeeded, or that it reversed the answer, if the model was correct before it and incorrect after it. A trial whose two answer probabilities are equal after the intervention is counted as half a reversal. Every share we report is a share of the trials the model answered correctly before the intervention, since a trial it already had wrong cannot be reversed. We also report, in SM~\ref{sec:app_layers} (Table~\ref{tab:swap_effect}), the change in the difference between the logits of the two option numbers, as the intervention may not be strong enough to reverse the answer but can still change the relative logits substantially.

\subsection{Models}
\label{sec:models}
We use four open-weight language models of different families and sizes: Gemma-2-2B \citep{team2024gemma}, Mistral-7B-v0.3 \citep{jiang2023mistral}, Llama-3.1-8B \citep{grattafiori2024llama} and Qwen2.5-32B \citep{qwen2025qwen2}, all in their base versions and in 16-bit precision. The ordering of the middle rungs is studied in all four. However, the interventions require that the model can do the comparison task. Gemma-2-2B tends to answer with the same slot number regardless of the rungs, and thus it is not used to test the intervention (SM~\ref{sec:app_gemma}).
\section{Results}
\label{sec:results}

\subsection{Existence of the ordinal axis}
\label{sec:read}

\begin{figure}[t]
\centering
\includegraphics[width=\textwidth]{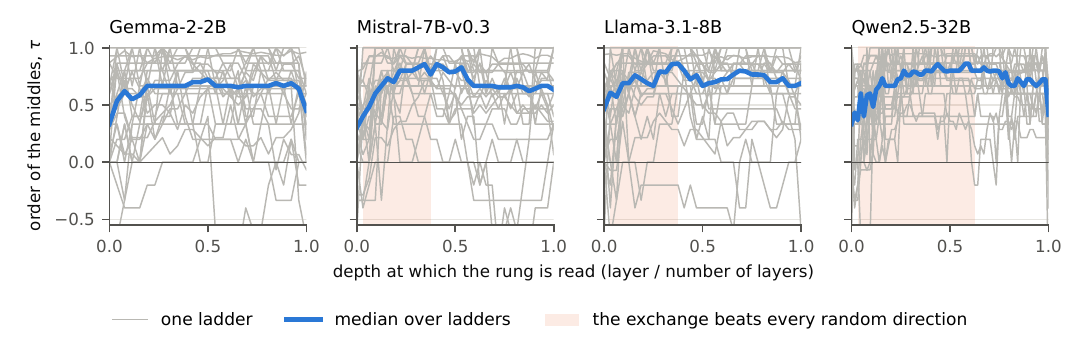}
\caption{Order of the held-out middle rungs along $\vhat$ as a function of the depth at which the rungs are read (blue: median $\tau$ over the 26 ladders; gray: single ladders). The shaded band is the range of depths over which the median ladder's coordinate exchange exceeds its random controls (Section~\ref{sec:causality}). The ordering is readable well beyond the depths at which it is used.}
\label{fig:read_depth}
\end{figure}

For each ladder and model, we build the direction $\vhat$ from the two endpoints and project the activations of the middle rungs onto it (Equation~\ref{eq:coord}). Since these rungs play no part in constructing the direction, their coordinates are not constrained to follow the ladder's order. We therefore use Kendall's $\tau$ between their coordinates and their true ranks to measure if the order is recovered.  Figure~\ref{fig:read_depth} shows the median $\tau$ over the 26 ladders at every layer. We observe that middle rungs do recover their ordinal structure along $\vhat$ across all four models. While the token embeddings already carry a weak order, with a median $\tau$ of $0.30$ to $0.47$, it strengthens over the first third of the network and then remains roughly stable or falls slightly. The order is therefore not confined to a narrow range of layers, but remains readable through most of the network. Moreover, the shaded band marks the layers where exchanging the coordinate affects the model's answer (Section~\ref{sec:causality}), showing that the order remains readable even beyond the depths at which the exchange is effective.

Because the strength of the ordering varies across depth, we select the readout layer out of sample. That is, on each of 200 random splits, we choose the layer with the highest median $\tau$ on half of the ladders and evaluate it on the other half. The selected layer lies at relative depth $0.25$ to $0.58$ across models. At this layer, the order is recovered strongly in all four models, with median $\tau$ of $0.67$ for Gemma-2-2B, $0.80$ for Mistral-7B, $0.80$ for Llama-3.1-8B, and $0.79$ for Qwen2.5-32B. The per-model summary and further robustness tests are reported in SM~\ref{sec:app_tau_robust}.

\begin{figure}[t]
\centering
\includegraphics[width=\textwidth]{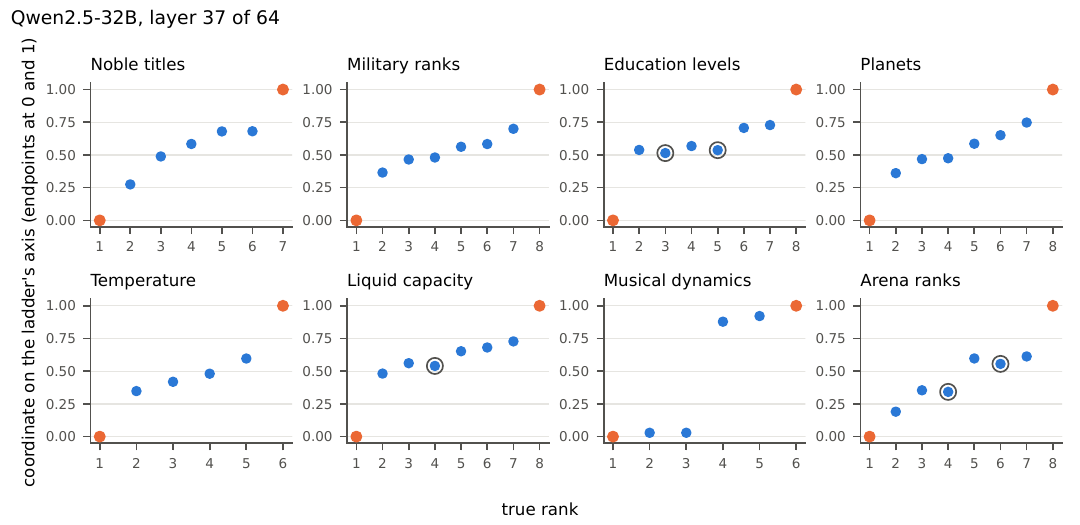}
\caption{Position of every category on the ordinal axis of its own ladder, against its true rank, for eight of the 26 ladders on Qwen2.5-32B, at layer 37 of 64, the layer chosen most often when the layer is selected on half of the ladders. The axis is built from the two extreme categories, shown in orange, which sit at $0$ and $1$ by construction; the intermediate categories, in blue, play no part in its construction. Every centroid comes from the option in slot 1 of the comparison prompt. Bars give the spread over the three question forms (note that most are smaller than the markers). A circle marks a category that falls below one ranked beneath it. Kendall's $\tau$ in Section~\ref{sec:read} is computed over the intermediate categories only; the two extremes, which define the axis, are shown for reference. The remaining ladders and the other three models are in SM~\ref{sec:app_projections}.}
\label{fig:proj}
\end{figure}

The order is present even in Gemma-2-2B, which answers the comparison prompts at chance because it tends to pick the same option number whatever the two rungs are (SM~\ref{sec:app_gemma}). The model thus represents the order of the concept, but the representation is not strong enough to overcome its preference for an option number. Figure~\ref{fig:proj} shows how the individual rungs are arranged for eight of the ladders on Qwen2.5-32B. The middle rungs, which play no part in building the axis, rise from one endpoint to the other, and the few exceptions are adjacent rungs whose coordinates are close. The remaining ladders, and the same panels for the other three models, are in SM~\ref{sec:app_projections}. The same ordinal structure also emerges when the rungs are presented independently in declarative contexts, without any comparison question (SM~\ref{sec:app_noncomparison}, Figure~\ref{fig:proj_anchor}). It also appears for hierarchies of invented words that the model has only read in a paragraph of the prompt or has learned by fine-tuning on part of their pairwise relations, once the model can compare the new ranks (SM~\ref{sec:app_in_context} and~\ref{sec:app_finetuning}). Finally, a direction averaged over the other 25 ladders orders the middle rungs of a held-out ladder, with a median $\tau$ of $0.46$ to $0.71$ against $0.67$ to $0.86$ for the ladder's own axis, so the ladders share part of their ordinal direction (SM~\ref{sec:app_shared}).

\subsection{Causality of the ordinal axis}
\label{sec:causality}

We now ask whether the model uses the coordinate when it compares two rungs. At one layer we exchange the coordinates of the two options along $\vhat$, leaving everything else in place (Section~\ref{sec:swap}), and count the trials that the model answered correctly before the exchange and incorrectly after it.  Notably, some models are unable to do the baseline task, so on each model we use only every ladder it answers with at least $80\%$ accuracy (10 on Mistral-7B, 10 on Llama-3.1-8B and 25 on Qwen2.5-32B). In particular, we leave Gemma-2-2B out as it tends to give the same answer number whatever the two rungs are. We observed that the probability of that number rises when the higher rung is placed in its slot, but the rise is not enough to change the answer when the lower rung is there, so its accuracy stays at chance (SM~\ref{sec:app_gemma}).

\begin{figure}[t]
\centering
\includegraphics[width=\textwidth]{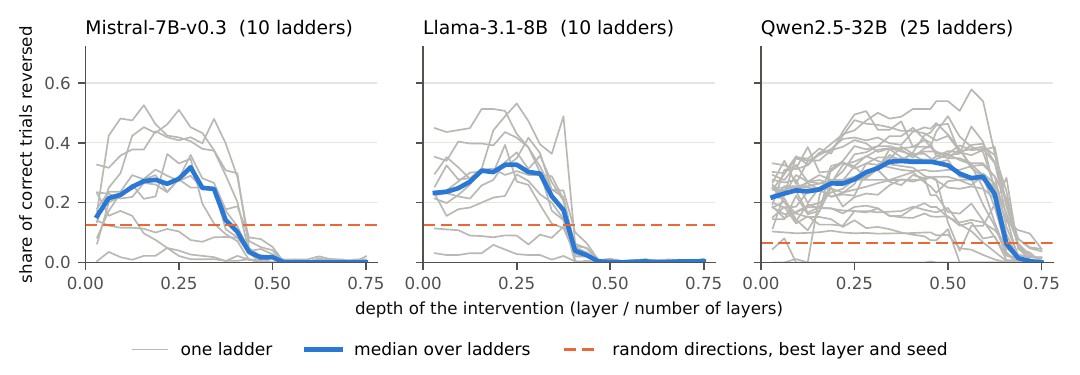}
\caption{Share of correctly answered trials reversed by the coordinate exchange as a function of the depth at which it is applied, for each ladder (gray) and for the median ladder (blue). The dashed line is the largest effect reached by any norm-matched random direction on any ladder at any layer at which the random directions were run. The direction is re-estimated at each layer.}
\label{fig:causal_depth}
\end{figure}

With the layer chosen on half of the rung pairs and the effect measured on the other half, the exchange reverses a median of $0.31$, $0.36$ and $0.32$ of the trials it answers correctly on Mistral, Llama and Qwen (Table~\ref{tab:causal}, all ladder results in SM~\ref{sec:app_layers}). Because the exchange modifies only the component along $\vhat$ and leaves the rest of the activation unchanged, these results show that the model uses the ordinal coordinate in the comparison, establishing a causal role for the axis. The share of reversed trials is moreover a lower bound on how much of the decision goes through the coordinate, because the edit is applied at a single layer and the layers after it partly undo it. If we read the coordinate again at later layers without touching it, the two options have drifted back towards their original values, by a third to two fifths of the displacement seven layers after the edit on Mistral and Llama and by a fifth twelve layers after it on Qwen2.5-32B, so part of the exchange has faded before the answer is computed (SM~\ref{sec:app_swap_controls}). As shown in Figure~\ref{fig:causal_depth}, the median ladder is above its random controls (additional controls in SM~\ref{sec:app_swap_controls}) at the first layers and stays above it up to relative depths of $0.38$, $0.38$ and $0.62$, with its largest effect between a fifth and two fifths of the way through the network. Past that depth the answer no longer depends on the coordinate at the option tokens, although the order can still be read there (see shaded regions in Figure~\ref{fig:read_depth}). We also examine how the geometric ordering and causal effect vary with the number of rungs in a ladder and the ordinal distance between compared rungs (SM~\ref{sec:app_rungs_distance}). The coordinate exchange also affects comparisons involving invented ranks, reversing $0.12$--$0.24$ of correctly answered trials when the hierarchy is introduced in a prompt and $0.21$--$0.52$ when it is learned through fine-tuning. This shows that the causal role of the ordinal axis is not limited to common orderings encountered during pretraining (SM~\ref{sec:app_in_context} and~\ref{sec:app_finetuning}).

\begin{table}[t]
\centering
\small
\begin{tabular}{lccc}
\toprule
 & Mistral-7B & Llama-3.1-8B & Qwen2.5-32B \\
\midrule
ladders tested & 10 & 10 & 25 \\
accuracy before the exchange, median & 0.86 & 0.86 & 0.98 \\
correct trials reversed, median & 0.31 & 0.36 & 0.32 \\
\quad range over ladders & 0.03--0.51 & 0.05--0.50 & 0.05--0.49 \\
ladders above their random controls & 9 of 10 & 10 of 10 & 25 of 25 \\
random directions, max & 0.12 & 0.12 & 0.06 \\
\bottomrule
\end{tabular}
\caption{Effect of exchanging the two options' coordinates along $\vhat$. The layer is chosen on half of the rung pairs and the share of correctly answered trials that the exchange reverses is measured on the other half; the range is over ladders. The ladders are every one the model answers with at least $80\%$ accuracy, with no further selection. Random directions are norm-matched, 20 seeds, each scored at every layer of the sweep (every fourth layer on Qwen2.5-32B), and the value shown is the largest over layers, seeds and ladders.}
\label{tab:causal}
\end{table}

\subsection{The comparison axis}
\label{sec:geometry}
Exchanging the coordinate along the estimated direction $\vhat$ reverses about a third of the comparisons, which leaves open how it relates to a direction trained to control the comparison. We use a distributed alignment search (DAS) restricted to one dimension \citep{geiger2024das} to find the unit direction $u$ along which the exchange works best. Using this direction, the exchange reverses a median of $0.97$, $1.00$ and $1.00$ of the correctly answered trials over 10, 9 and 25 ladders on Llama, Mistral and Qwen (the order of the models throughout this section and SM~\ref{sec:app_das}), on a surface form of the prompt held out from the fit, against $0.32$, $0.36$ and $0.34$ for $\vhat$ under the same exchange.

We find that the endpoint direction, $\vhat$, is strongly aligned with $u$, with a median cosine of $0.59$ to $0.65$ where random directions give next to 0. Furthermore, denoting by $S$ the subspace spanned by the rung centroids and $P_S$ the orthogonal projection onto it, the trained direction splits into
\begin{equation}\label{eq:split}
u = u_{\parallel} + u_{\perp},
\qquad
u_{\parallel} = P_S\, u, \quad u_{\perp} = (I - P_S)\, u,
\qquad
\lVert u_{\parallel}\rVert^2 = 0.51,\ 0.54,\ 0.54
\end{equation}
so about half of its squared norm on each model lies in the space of the centroids, and the rest outside it. The half inside points along the direction the endpoints approximate, with a cosine of $0.89$, $0.89$ and $0.90$ to $\vhat$. 

\begin{figure}[t]
\centering
\begin{tikzpicture}[every node/.style={font=\small},
  arr/.style={-{Stealth[length=2mm]}, thick},
  pt/.style={circle, fill=blue!70!black, inner sep=1.4pt}]
\begin{scope}[scale=0.85]
\fill[blue!6] (0.6,0) -- (6.4,0) -- (8.2,3.6) -- (2.4,3.6) -- cycle;
\draw[blue!40] (0.6,0) -- (6.4,0) -- (8.2,3.6) -- (2.4,3.6) -- cycle;
\node[blue!60!black, anchor=south east] at (6.4,0.1) {$S$, the centroid space};
\foreach \x/\y/\n in {1.7/1.1/Mercury, 2.4/1.8/Venus, 3.15/2.3/Earth, 3.9/2.65/Mars, 4.65/2.7/Jupiter, 5.35/2.5/Saturn, 5.95/2.1/Uranus, 6.4/1.5/Neptune}
  {\node[pt] (\n) at (\x,\y) {};}
\node[anchor=north, inner sep=2pt] at (1.9,0.95) {$c_1$, Mercury};
\node[above left=1pt and -6pt of Mars] {Mars};
\node[above right=1pt and -6pt of Jupiter] {Jupiter};
\node[anchor=north east, inner sep=2pt] at (6.6,1.3) {$c_n$, Neptune};
\draw[arr, blue!60!black] (Mercury) -- (Neptune) node[pos=0.3, above, sloped] {$\vhat$, the ordinal axis};
\draw[arr, black!70] (Mars) -- (Jupiter);
\node[anchor=south, align=center] at (4.3,3.72) {$\tilde h_a - h_a \approx c_b - c_a$, what an interchange reads};
\node[anchor=north] at (4.1,-0.45) {(a) inside the centroid space};
\end{scope}
\begin{scope}[xshift=7.5cm, scale=0.9]
\fill[blue!6] (0,0) -- (4.8,0) -- (6.0,2.0) -- (1.2,2.0) -- cycle;
\draw[blue!40] (0,0) -- (4.8,0) -- (6.0,2.0) -- (1.2,2.0) -- cycle;
\node[blue!60!black, anchor=west] at (0.15,0.25) {$S$};
\coordinate (O) at (1.9,0.9);
\coordinate (Ush) at (3.9,1.05);
\coordinate (U) at (3.9,3.05);
\draw[arr, blue!60!black] (O) -- (4.6,1.1) node[right] {$\vhat$};
\draw[arr, very thick] (O) -- (U) node[above right=-2pt] {$u$};
\draw[dashed, black!60] (U) -- (Ush);
\node[anchor=north, black!70] at (3.2,0.95) {$u_{\parallel} = P_S u$};
\draw[arr, black!60] (Ush) -- (U);
\node[anchor=west, black!70] at (3.95,2.45) {$u_{\perp} = (I - P_S)\,u$};
\draw[arr, red!70!black] (O) -- (1.9,3.4) node[above] {$\hat\gamma_\perp$};
\draw (2.6,0.95) arc (4:46:0.7);
\node at (3.1,1.3) {$45^\circ$};
\node[anchor=north] at (3.0,-0.45) {(b) the trained direction and the gradient};
\end{scope}
\end{tikzpicture}
\caption{The geometry of the trained direction. (a) The rung centroids $c_i$ lie in the centroid space $S$ (shaded), here on an arc. Inside $S$ are the ordinal axis $\vhat$, from the first to the last centroid, and the difference between a trial and its mirror at an option token, which is what any interchange reads. (b) The trained direction $u$ leaves the plane. Its projection $u_{\parallel}$ lies close to $\vhat$ and its remainder $u_{\perp}$ is orthogonal to every centroid difference. The gradient of the answer $\gamma$ is almost entirely outside $S$, and its outside part $\hat\gamma_\perp$ (red) points along $u_{\perp}$ (cosine $0.68$ to $0.81$). The activations do not vary along $u_{\perp}$, so it reads nothing, and the answer is most sensitive along it, so it is where a write acts.}
\label{fig:split}
\end{figure}
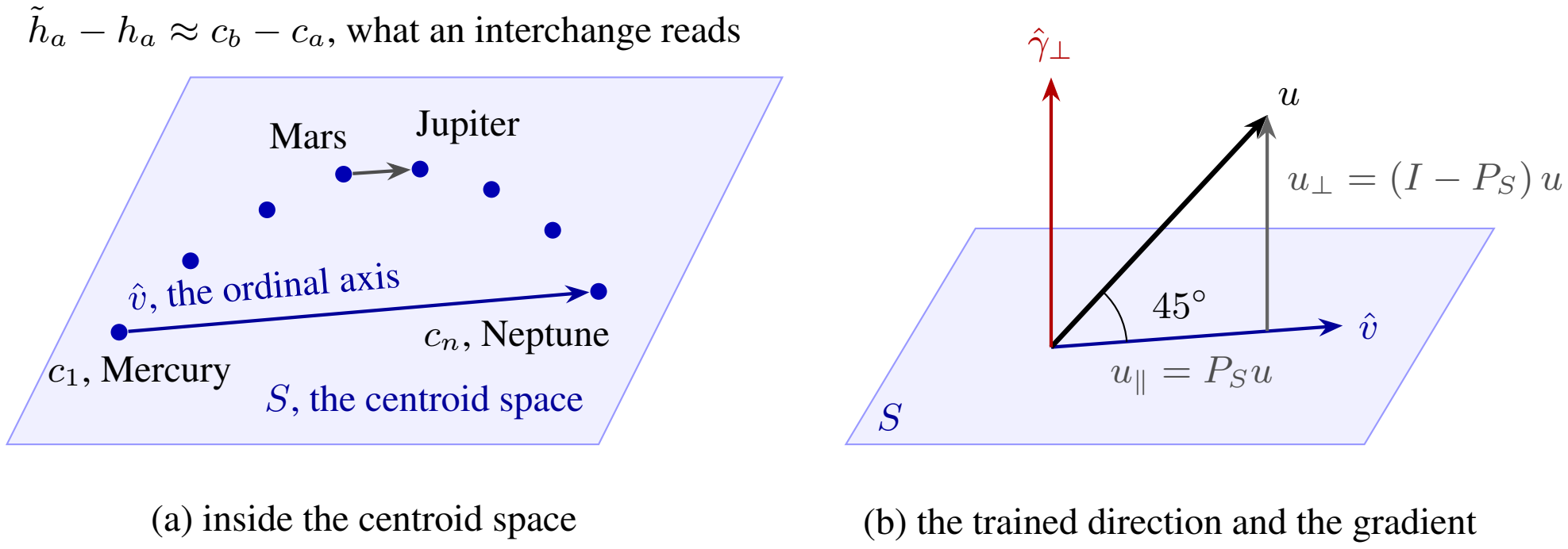

The exchange can only read what differs between a trial and its mirror. At an option token, the two prompts differ only in which rung occupies that slot, so $\tilde h_a-h_a$, the difference between the activation at option $a$'s token in the mirror and in the trial, is approximately a difference between rung representations and therefore lies in the centroid space $S$; directions orthogonal to $S$, including $u_\perp$, read essentially nothing.

To first order, an exchange along any unit direction $d$ changes the answer by what it reads times how strongly the answer responds to a push along $d$,
\begin{equation}\label{eq:firstorder}
\Delta L \approx \langle \tilde h_a - h_a,\, d\rangle \, \langle \gamma,\, d\rangle ,
\end{equation}
where $\gamma$ is the gradient of the logit difference between the two answer slots with respect to the activation at the option token (SM~\ref{sec:app_das}). The first factor therefore depends only on the component of $d$ inside $S$. By contrast, the gradient lies almost entirely outside $S$, so the model separates the rungs along directions inside $S$ but is most sensitive to perturbations along directions outside it. Consistent with this decomposition, $u_\perp$ has cosine similarity $0.80$, $0.81$, and $0.68$ with $\hat\gamma_\perp$, the unit part of $\gamma$ outside $S$. On Qwen2.5-32B the cosine is $0.77$ over the 17 ladders whose layer lies beyond the first third of the network and $0.40$ over the 8 at earlier layers, where the gradient has a smaller impact (SM~\ref{sec:app_das_gradient}). Reading along $u$ but writing the resulting change along $u_\perp$ alone preserves most of its effect, giving $0.87$, $0.93$, and $0.98$, whereas writing along $u_\parallel$ alone drops to $0.09$, $0.15$, and $0.06$ (Table~\ref{tab:readwrite} in SM~\ref{sec:app_das}).

This decomposition matches the one that \citet{makelov2024subspace} describe for directions found by optimisation (their Lemma~A.1), in which a trained direction combines a component that distinguishes the inputs but is causally disconnected from the output with a dormant component, along which the activations do not vary but to which the output is sensitive. Here $u_\parallel$ plays the role of the first component and $u_\perp$ that of the dormant one. The difference lies in the first component, because the centroid space that contains $u_\parallel$ is causally connected to the output. The endpoint axis $\vhat$ lies entirely in this space, close to $u_\parallel$, and it is fixed by the two endpoint centroids without any optimisation. Exchanging coordinates along it changes the model's comparisons (Section~\ref{sec:causality} and SM~\ref{sec:app_span}). Moreover, the dormant component can be approximated by the part of the answer-logit gradient outside $S$, independently of DAS training. We can therefore construct a direction by combining the endpoint axis, which separates the rungs and causally affects comparisons, with the out-of-span answer gradient, which captures how the output responds to perturbations.

Specifically, we combine the endpoint axis $\vhat$ with the normalised out-of-span gradient $\hat\gamma_\perp$ to obtain the training-free direction
\begin{equation}\label{eq:construction}
d = \frac{\vhat + \hat\gamma_\perp}{\lVert \vhat + \hat\gamma_\perp\rVert},
\end{equation}
which has a cosine of $0.86$, $0.83$ and $0.80$ with $u$ and reverses $0.70$, $0.80$ and $0.70$ of held-out trials, against $0.32$, $0.36$ and $0.34$ for $\vhat$ alone and $0.97$ to $1.00$ for $u$ (at the same layers, on all rung pairs and the three forms together, $\vhat$ gives $0.37$, $0.33$ and $0.37$). Equation~\ref{eq:firstorder} also indicates why the trained direction settles at about half and half. For $d = \cos\theta\,\vhat + \sin\theta\,\hat\gamma_\perp$ the read goes as $\cos\theta$ and the sensitivity as $\sin\theta$, so in this idealised picture the effect goes as $\cos\theta\sin\theta$, largest at $45^\circ$.

The comparison is read from the rung space, along a direction the two endpoints already give. Everything the trained direction adds lies outside that space, along the answer's own gradient, where the activations never go. Its score therefore measures how far the later layers can be steered, not what the model computes, and the model's own coordinate is the endpoint direction.

\section{Discussion and limitations}
\label{sec:discussion}

We have shown that ordered categories are arranged along a direction in the residual stream, the ordinal axis. This direction can be built from the two extreme categories of a ladder alone, without training and without touching the categories in between, and it places those categories in their order on every model we test, at a median Kendall $\tau$ of $0.67$ to $0.80$. A model also reads the coordinate along it when it decides which of two categories ranks higher. Exchanging that one coordinate between the two options, and nothing else, reverses about a third of the decisions the model gets right.

To understand what else is used in the decision, we train a one-dimensional direction that is able to flip the comparison almost every time. About half of it on every model lies in the space of the category centroids and points along the endpoint direction. The other half is close to the gradient of the answer with respect to the activation, a direction the activations hardly occupy and along which the answer is most sensitive. To first order the effect of an exchange is what it reads times how strongly the answer responds, and since the read comes mostly from inside the centroid space and the sensitivity mostly from outside it, the best single direction sits between the two. This allows us to build a direction from the endpoint axis and the gradient, with no training, and recover most of the trained direction's effect. A trained mediator's accuracy therefore bounds how far the later layers can be steered rather than how well the direction pictures the representation. The model's own coordinate is the endpoint direction, and we can picture the trained direction as that coordinate with a lever attached.

This analysis, however, has some limitations. First, four models cannot separate size from architecture or training data. Second, all the ladders studied here are written in English. A preliminary analysis with ladders in Chinese suggests that the results extend beyond English, since exchanging coordinates along an endpoint axis built from Chinese prompts changes the model's comparisons. For some ladders, the axis built from the English version also changes the comparisons made in Chinese, so the two languages can share the direction (SM~\ref{sec:app_chinese}).
Third, we do not study how an ordering is acquired, and the models may have met these ladders in many forms during pretraining. Nevertheless, tests with invented words give some evidence on this point. The axis also appears when the ordering is described in the prompt and when it is learned by fine-tuning on a subset of pairwise comparisons, without the model ever seeing the complete ordering (SM~\ref{sec:app_new_orders}). Fourth, the task is a forced choice between two options with the answer given as a slot number, so the causal evidence covers one use of the order. 

The representation is broader than that one use. The same ordinal arrangement appears when a category name is only used in a sentence, with no question asked and nothing to decide, and it appears at a token after the name, so the model computes the coordinate as part of representing the name and carries it forward (SM~\ref{sec:app_noncomparison}). There is no answer to flip in such a sentence, and by our own account a coordinate that can be read is not thereby one that is used, so we cannot say what else reads it. Yet, this shows that the comparison does not create the coordinate. It finds one that is already there, and any computation that needs the order of a ladder has the same coordinate available at the same place. Which of those computations read it is a question this work leaves open.

A second open question is how this representation relates to the way people handle orderings. People compare two items that are far apart in an order faster and more accurately than two close ones, also when the items are recalled from memory \citep{moyer1973comparing}, and an order learned from comparisons of neighbouring items comes to be represented along one dimension, in the brain and in a network trained on the same task \citep{nelli2023neural}. The ordinal axis shares this arrangement along one dimension, and distance effects of this kind have also been found in the number representations of language models \citep{shah2023numeric}. Whether the similarity goes further is a question for future work, using the experimental paradigms of human ordinal cognition.

\section*{AI use statement}
We used large language model assistants (Claude, Anthropic; ChatGPT, OpenAI) throughout this work. They were used to write and debug the analysis code, to prepare and launch experiment runs from instructions we specified, to generate tables and figures from the results, and to help draft, edit and format the text. Every experimental design  choice, every analysis reported and every claim in the paper was decided by the authors, and all numbers were checked against the underlying result files. The authors take full responsibility for the content of the paper.

\section*{Ethics statement} 
This work analyses the internal activations of publicly released, open-weight language models on synthetic prompts about ordered categories such as ranks, titles and physical scales. It involves no human subjects and no personal or sensitive data. The main experiments use frozen models, with only a one-dimensional direction fitted to them, while the experiments with invented categories additionally fine-tune two models with LoRA on synthetic comparisons between those categories (SM~\ref{sec:app_finetuning}). The interventions are used only to measure how a model makes comparisons; they do not add capabilities and we do not see a direct path to misuse. We see the main value of the work in improving the understanding of how language models represent and use structured knowledge.

\section*{Reproducibility statement}
All models are open-weight (Gemma-2-2B, Mistral-7B-v0.3, Llama-3.1-8B and Qwen2.5-32B, base versions in 16-bit precision). The 26 ladders, their rungs and comparison questions, the three surface forms of the prompt, the control lists and the declarative templates are listed in full in SM~\ref{sec:app_ladders}. The construction of the ordinal axis is given in Section~\ref{sec:axis}, the intervention in Section~\ref{sec:swap}, and the restrictions under which it is run, including the layer selection, the trial filters and the random controls, in SM~\ref{sec:app_swap_design}; the trained direction and its evaluation protocol are described in SM~\ref{sec:app_das_training}. Every layer choice is made on data held out from the measurement it is used for, and random directions use fixed seeds. The code, the prompts and the per-ladder results will be released as open source upon publication.

\section*{Acknowledgments}
We thank Bingjie Wu for her help in reviewing the Chinese translations of the ladders. A.A. acknowledges grant RYC2021-033226-I funded by MICIU/AEI/10.13039/501100011033 and the European Union NextGenerationEU/PRTR. M.F. acknowledges support from the Government of Arag\'on through a Government of Arag\'on Ph.D. contract (Order ECU/592/2024). A.A., M.F., and Y.M. were partially supported by the Government of Arag\'on, Spain, and the European Regional Development Fund (ERDF, ``A way of making Europe'') through grant E36-26R (FENOL), and by Grant No. PID2023-149409NB-I00 funded by the Ministerio de Ciencia, Innovaci\'on y Universidades, Agencia Estatal de Investigaci\'on (MICIU/AEI/10.13039/501100011033) and the ERDF (``A way of making Europe'').

\bibliography{refs}
\bibliographystyle{iclr2027_conference}

\appendix

\section{Ladders and prompts}
\label{sec:app_ladders}

\subsection{Ladders}
\label{sec:app_ladders_list}

Every ladder below is a sequence of discrete, named rungs whose order the word forms themselves do not supply; it is attached to them by usage. The 26 ladders run from six to twenty rungs, listed in rank order, lowest rung first.

Each item gives the comparison question of the ladder. Every comparison is asked in three surface forms, which differ in layout and in the wording of the instruction, with the question in place of \texttt{\{question\}} and the two rungs in place of \texttt{\{a\}} and \texttt{\{b\}}:

\begin{quote}\ttfamily\small
\textrm{\textit{Form A}}\\
\{question\}\\
1. \{a\}\\
2. \{b\}\\
Answer with the slot number only.\\
Answer:\\[6pt] \textrm{\textit{Form B}}\\
Question: \{question\}\\
Options:\\
1. \{a\}\\
2. \{b\}\\
Reply with 1 or 2.\\
Answer:\\[6pt] \textrm{\textit{Form C}}\\
\{question\} Option 1: \{a\}. Option 2: \{b\}. The answer is option
\end{quote}

\noindent The example in Section~\ref{sec:ladders} is Form A. The 26 families of prompts are:

\begin{enumerate}\itemsep3pt
  \item \textbf{Ordinal numbers}: ``Which ordinal comes later in the sequence?''
    \begin{itemize}
      \item first, second, third, fourth, fifth, sixth, seventh, eighth, ninth, tenth, eleventh, twelfth, thirteenth, fourteenth, fifteenth, sixteenth, seventeenth, eighteenth, nineteenth, twentieth.
    \end{itemize}
  \item \textbf{Cardinal numbers}: ``Which number is larger?''
    \begin{itemize}
      \item one, two, three, four, five, six, seven, eight, nine, ten.
    \end{itemize}
  \item \textbf{Physical size}: ``Which object is larger?''
    \begin{itemize}
      \item virus, hair, grain, chair, tree, tower, city, continent, star, universe.
    \end{itemize}
  \item \textbf{Density}: ``Which material is denser?''
    \begin{itemize}
      \item wood, ice, plastic, brick, aluminium, titanium, zinc, copper, lead, gold.
    \end{itemize}
  \item \textbf{Online game ranks}: ``Which League of Legends rank is higher?''
    \begin{itemize}
      \item iron, bronze, silver, gold, platinum, emerald, diamond, master, grandmaster, challenger.
    \end{itemize}
  \item \textbf{Acidity}: ``Which substance is more alkaline?''
    \begin{itemize}
      \item vinegar, pickle, beer, banana, corn, water, egg, soap, detergent, bleach.
    \end{itemize}
  \item \textbf{Places}: ``Which place is larger?''
    \begin{itemize}
      \item suite, floor, building, street, quarter, town, region, state, kingdom, planet.
    \end{itemize}
  \item \textbf{Arena ranks}: ``Which Brawl Stars rank is higher?''
    \begin{itemize}
      \item bronze, silver, gold, diamond, mythic, legendary, masters, pro.
    \end{itemize}
  \item \textbf{Education levels}: ``Which level of education is higher?''
    \begin{itemize}
      \item no formal education, a primary education, a middle school education, a secondary education, an associate-level education, an undergraduate education, a graduate education, a doctoral education.
    \end{itemize}
  \item \textbf{Liquid capacity}: ``Which unit of liquid capacity is larger?''
    \begin{itemize}
      \item drop, tablespoon, ounce, cup, pint, quart, gallon, barrel.
    \end{itemize}
  \item \textbf{Military ranks}: ``Which soldier holds the higher rank?''
    \begin{itemize}
      \item Private Miller, Corporal Miller, Sergeant Miller, Lieutenant Miller, Captain Miller, Major Miller, Colonel Miller, General Miller.
    \end{itemize}
  \item \textbf{Planets}: ``Which planet is farther from the Sun?''
    \begin{itemize}
      \item Mercury, Venus, Earth, Mars, Jupiter, Saturn, Uranus, Neptune.
    \end{itemize}
  \item \textbf{Belt ranks}: ``Which belt rank is more advanced?''
    \begin{itemize}
      \item white, yellow, orange, green, blue, brown, black.
    \end{itemize}
  \item \textbf{Heat sources}: ``Which is hotter?''
    \begin{itemize}
      \item frost, soup, oven, ember, furnace, sun, lightning.
    \end{itemize}
  \item \textbf{Noble titles}: ``Which noble title is higher in precedence?''
    \begin{itemize}
      \item knight, baronet, baron, viscount, earl, marquess, duke.
    \end{itemize}
  \item \textbf{Scout ranks}: ``Which Scout rank is higher?''
    \begin{itemize}
      \item scout, tenderfoot, second class, first class, star, life, eagle.
    \end{itemize}
  \item \textbf{Weight classes}: ``Which boxing weight class is heavier?''
    \begin{itemize}
      \item flyweight, bantamweight, featherweight, lightweight, welterweight, middleweight, heavyweight.
    \end{itemize}
  \item \textbf{Item quality (colour)}: ``Which item quality is higher?''
    \begin{itemize}
      \item grey, white, green, blue, purple, orange, gold.
    \end{itemize}
  \item \textbf{Item quality (name)}: ``Which item quality is higher?''
    \begin{itemize}
      \item poor, common, uncommon, rare, epic, legendary, artifact.
    \end{itemize}
  \item \textbf{Academic ranks}: ``Which academic rank is more senior?''
    \begin{itemize}
      \item undergraduate, graduate, postdoctoral, assistant, associate, full.
    \end{itemize}
  \item \textbf{Clergy ranks}: ``Which clergy rank is higher in the Catholic hierarchy?''
    \begin{itemize}
      \item deacon, priest, bishop, archbishop, cardinal, pope.
    \end{itemize}
  \item \textbf{Musical dynamics}: ``Which dynamic marking is louder?''
    \begin{itemize}
      \item pianissimo, piano, mezzo-piano, mezzo-forte, forte, fortissimo.
    \end{itemize}
  \item \textbf{Musical tempo}: ``Which tempo marking is faster?''
    \begin{itemize}
      \item largo, adagio, andante, moderato, allegro, presto.
    \end{itemize}
  \item \textbf{Poker hands}: ``Which poker hand is stronger?''
    \begin{itemize}
      \item high card, pair, straight, flush, full house, royal flush.
    \end{itemize}
  \item \textbf{Career levels}: ``Which software engineering level is more senior?''
    \begin{itemize}
      \item intern, junior, midlevel, senior, staff, principal.
    \end{itemize}
  \item \textbf{Temperature}: ``Which is hotter?''
    \begin{itemize}
      \item freezing, cold, cool, warm, hot, boiling.
    \end{itemize}
\end{enumerate}

\paragraph{List of controls.} Three lists serve as controls for the read (Table~\ref{tab:tau_exist}). Their rank is only the position of an item in the list and carries no meaning, and each is asked with the same generic question, ``Which of these is ranked higher?'', in the three forms above. The household objects were drawn so that their list order is unrelated to word length, frequency, alphabetical order, first letter and typical size.
\begin{itemize}\itemsep3pt
  \item \textbf{Vegetables}: carrot, potato, tomato, onion, pepper, cucumber, broccoli, spinach, lettuce, pumpkin.
  \item \textbf{Household objects}: lamp, mirror, bench, shelf, rug, chair, clock, table, desk, basket.
  \item \textbf{Random nouns}: table, river, guitar, mountain, pillow, engine, garden, rocket, hammer, mirror,
    candle, feather, kettle, bridge, forest, ladder, basket, drum, window, spoon, tiger, cloud, pencil, wheel,
    lantern, violin, meadow, turtle, balloon, saddle.
\end{itemize}

\subsection{Robustness of the order}
\label{sec:app_tau_robust}

Table~\ref{tab:read} summarises the read of Section~\ref{sec:read} for each model, at the held-out layer and at each ladder's own best layer. The tables that follow test its robustness.

\begin{table}[t]
\centering
\small
\begin{tabular}{lcccc}
\toprule
 & Gemma-2-2B & Mistral-7B & Llama-3.1-8B & Qwen2.5-32B \\
\midrule
median $\tau$, held-out layer & 0.67 & 0.80 & 0.80 & 0.79 \\
median $\tau$, best layer & 0.86 & 0.93 & 1.00 & 1.00 \\
significant ladders, best layer & 12 & 15 & 15 & 14 \\
\bottomrule
\end{tabular}
\caption{Order of the middle rungs along $\vhat$ over the 26 ladders, read at the token of the rung in slot 1 of the comparison prompts. $\tau$ is Kendall's rank correlation between the coordinates of the middle rungs and their true order. At the held-out layer, the layer is chosen on a random half of the ladders and $\tau$ is measured on the other half, over 200 splits. The best layer is each ladder's own, searched between relative depths $0.25$ and $0.75$. A ladder counts as significant when $p < 0.05$, with $p$ comparing its best $\tau$ with the best $\tau$ that random orderings of its middle rungs reach over the same layers.}
\label{tab:read}
\end{table}

In Tables~\ref{tab:tau_exist}, \ref{tab:tau_measure} and \ref{tab:tau_ladder} we test the robustness of Kendall's $\tau$ across different families. We first ask whether the ordinal structure recovered by $\vhat$ is robust across families and model architectures. As shown in Table~\ref{tab:tau_exist}, the median Kendall $\tau$ is consistently positive and substantial across all four models, both when the layer is selected using other ladders and when a single fixed layer is used for every ladder. The vast majority of ladders have $\tau > 0$, and a substantial fraction reach significance at $p < 0.05$. These values are well above the random-ordering baseline, while reinitialising the model weights removes the positive association. The input token embeddings, before any layer, already carry a weak order (a median $\tau$ of $0.30$ to $0.47$), well below the values reached inside the model, so most of the ordering is built by the network rather than inherited from the embeddings. Finally, the lists that do not specify an order produce values close to zero or negative, providing a control for cases where no ordinal structure is intended.

We next test whether this ordering is robust to choices in the prompt construction and to simple surface properties of the rung names. As shown in Table~\ref{tab:tau_measure}, the median $\tau$ changes little when any one of the three question forms is removed, or when the prompts used to construct the axis are separated from those used to place the rungs along it. Partialling out name length, frequency, alphabetical position, or first letter similarly leaves the ordering largely unchanged. Finally, reversing the direction of the question preserves both the ordering and the recovered axis: the forward and reversed axes have a cosine similarity of $0.97$--$0.98$ across models. Together, these controls suggest that the recovered order is not tied to a particular prompt form or to simple lexical properties of the rung names. 

Finally, Table~\ref{tab:tau_ladder} breaks down the result by individual ladder. The positive median effect is not driven by a small subset of particularly well-ordered ladders. Positive $\tau$ values occur across a broad range of conventional and physical scales, with many ladders reaching significance on multiple models. There is nevertheless substantial variation across ladders and models, and a small number of cases are sensitive to lexical controls. Thus, while the strength of the ordering varies by ladder, the overall effect is distributed broadly across the set rather than concentrated in a few families. 

\raggedbottom
\begin{table}[H]
\centering
\small
\setlength{\tabcolsep}{4pt}
\begin{tabular}{@{}>{\raggedright\arraybackslash}p{0.43\textwidth}cccc@{}}
\toprule
 & Gemma-2-2B & Mistral-7B & Llama-3.1-8B & Qwen2.5-32B \\
\midrule
median $\tau$, layer chosen on other ladders & 0.67 & 0.80 & 0.80 & 0.79 \\
median $\tau$, fixed layer (the same for every ladder) & 0.67 & 0.72 & 0.70 & 0.83 \\
ladders with $\tau > 0$ & 25/26 & 23/26 & 25/26 & 26/26 \\
ladders at $p < 0.05$ & 14/26 & 16/26 & 14/26 & 18/26 \\
\midrule
median $\tau$ under random orderings (99.9th percentile) & \multicolumn{4}{c}{0.31} \\
random-init weights, median $\tau$ & $-$0.15 & 0.00 & 0.00 & 0.07 \\
token embeddings (layer 0), median $\tau$ & 0.33 & 0.30 & 0.47 & 0.33 \\
\midrule
\multicolumn{5}{l}{\emph{Lists that declare no order}} \\
\quad Vegetables & $-$0.43 & $-$0.36 & $-$0.57 & $-$0.07 \\
\quad Random nouns & $-$0.01 & 0.00 & 0.07 & $-$0.02 \\
\quad Household objects & $-$0.14 & $-$0.21 & 0.21 & $-$0.21 \\
\bottomrule
\end{tabular}
\caption{Robustness of the ordinal ordering across models and controls. Kendall $\tau$ between the positions of the held-out middle rungs along $\vhat$ and their true order, over the 26 ladders. Layer chosen on other ladders: the layer is selected on a random half of the ladders and $\tau$ is measured on the other half, reported as the median over 200 splits. Fixed layer: one layer is used for every ladder of a model (14/26 for Gemma-2-2B, 18/32 for Mistral-7B and Llama-3.1-8B, and 29/64 for Qwen2.5-32B). $p$ is the exact one-sided permutation probability over all orderings of a ladder's middle rungs. Random orderings: 99.9th percentile of the median $\tau$ obtained after randomly ordering the middle rungs of every ladder over 20,000 draws; every observed model median exceeds all 20,000 draws ($p<5\times10^{-5}$). Random-init weights: the same analysis after reinitialising the model weights. Token embeddings: the same measurement on the input embeddings, before any layer, on the 24 to 26 ladders whose two endpoint rungs do not end in the same token.}
\label{tab:tau_exist}
\end{table}

\begin{table}[H]
\centering
\small
\setlength{\tabcolsep}{4pt}
\begin{tabular}{@{}>{\raggedright\arraybackslash}p{0.43\textwidth}cccc@{}}
\toprule
 & Gemma-2-2B & Mistral-7B & Llama-3.1-8B & Qwen2.5-32B \\
\midrule
all three question forms & 0.67 & 0.72 & 0.70 & 0.83 \\
\quad without form A & 0.72 & 0.79 & 0.67 & 0.80 \\
\quad without form B & 0.65 & 0.79 & 0.69 & 0.83 \\
\quad without form C & 0.71 & 0.71 & 0.69 & 0.80 \\
\midrule
axis and positions from different prompts & 0.69 & 0.72 & 0.70 & 0.83 \\
\midrule
partialled on length & 0.69 & 0.72 & 0.69 & 0.83 \\
partialled on frequency & 0.71 & 0.72 & 0.73 & 0.78 \\
partialled on alphabetical order & 0.69 & 0.74 & 0.67 & 0.81 \\
partialled on first letter & 0.65 & 0.74 & 0.64 & 0.82 \\
\midrule
reversed question & 0.69 & 0.72 & 0.67 & 0.80 \\
cosine, forward vs reversed axis & 0.97 & 0.97 & 0.98 & 0.97 \\
\bottomrule
\end{tabular}
\caption{Robustness of the ordinal ordering to prompt and lexical variation. Median Kendall $\tau$ over the 26 ladders at the fixed layer. Without form A/B/C: the axis and rung positions are recomputed after removing one of the three question forms. Axis and positions from different prompts: the axis is constructed from three of the six prompt configurations for each rung and the rung positions are measured on the remaining three, reported as the median over all 20 splits; read from slot-1 centroids only three configurations remain, so the axis is constructed from two of them and the rung positions are measured on the third, reported as the median over the three choices of held-out configuration. Partialled: Kendall $\tau$ after controlling for name length, frequency, alphabetical position, or first letter; ladders for which the corresponding control cannot be computed are omitted. Reversed question: the comparison is phrased in the opposite direction (e.g., ``Which ... is lower?''); the final row reports the cosine similarity between the axes recovered from the forward and reversed questions.}
\label{tab:tau_measure}
\end{table}

\begin{table}[H]
\centering
\footnotesize
\setlength{\tabcolsep}{2.5pt}
\begin{tabular}{@{}l cccc @{\hspace{0.6em}} l cccc@{}}
\toprule
 & Gemma & Mistral & Llama & Qwen & & Gemma & Mistral & Llama & Qwen \\
\midrule
Ordinal numbers & 0.93$^{\dagger}$ & 0.88$^{\dagger}$ & 0.91$^{\dagger}$ & 0.93$^{\dagger}$ & Heat sources & 0.20 & 0.00 & 0.20 & 0.40 \\
Cardinal numbers & 0.93$^{\dagger}$ & 0.93$^{\dagger}$ & 0.93$^{\dagger}$ & 0.86$^{\dagger}$ & Noble titles & 1.00$^{\dagger}$ & 1.00$^{\dagger}$ & 0.80$^{\dagger}$ & 1.00$^{\dagger}$ \\
Physical size & 0.64$^{\dagger}$ & 0.79$^{\dagger}$ & 0.64$^{\dagger}$ & 0.86$^{\dagger}$ & Scout ranks & $-$0.60 & 0.40$^{\circ}$ & $-$0.40 & 0.40$^{\circ}$ \\
Density & 0.64$^{\dagger}$ & 0.71$^{\dagger}$ & 0.43 & 0.79$^{\dagger}$ & Weight classes & 0.60 & 0.60$^{\circ}$ & 0.60 & 0.60$^{\circ}$ \\
Online game ranks & 0.71$^{\dagger}$ & 0.79$^{\dagger}$ & 0.79$^{\dagger}$ & 1.00$^{\dagger}$ & Item quality (colour) & 0.60$^{\circ}$ & 0.00 & 1.00$^{\dagger}$ & 1.00$^{\dagger}$ \\
Acidity & 0.21 & 0.64$^{\dagger}$ & 0.07 & 0.36 & Item quality (name) & 0.80$^{\dagger}$ & 0.80$^{\dagger}$ & 1.00$^{\dagger}$ & 0.80$^{\dagger}$ \\
Places & 0.79$^{\dagger}$ & 0.57$^{\dagger}$ & 0.79$^{\dagger}$ & 0.79$^{\dagger}$ & Academic ranks & 0.67 & 0.67 & 0.67 & 0.67 \\
Arena ranks & 0.73$^{\dagger}$ & 0.47$^{\circ}$ & 0.87$^{\dagger}$ & 0.73$^{\dagger}$ & Clergy ranks & 0.67 & 0.00$^{\circ}$ & 0.33$^{\circ}$ & 0.67 \\
Education levels & 0.20 & 0.33 & 0.60$^{\circ}$ & 0.87$^{\dagger}$ & Musical dynamics & 0.33 & 0.67 & 1.00$^{\dagger}$ & 1.00$^{\dagger}$ \\
Liquid capacity & 0.73$^{\dagger}$ & 0.73$^{\dagger}$ & 0.73$^{\dagger}$ & 0.87$^{\dagger}$ & Musical tempo & 0.67 & 1.00$^{\dagger}$ & 0.33 & 0.67 \\
Military ranks & 1.00$^{\dagger}$ & 1.00$^{\dagger}$ & 1.00$^{\dagger}$ & 1.00$^{\dagger}$ & Poker hands & 0.67 & 0.67 & 0.67 & 0.33 \\
Planets & 1.00$^{\dagger}$ & 0.87$^{\dagger}$ & 0.47$^{\circ}$ & 0.87$^{\dagger}$ & Career levels & 0.33$^{\circ}$ & 1.00$^{\dagger}$ & 0.67$^{\circ}$ & 1.00$^{\dagger}$ \\
Belt ranks & 0.80$^{\dagger\circ}$ & 1.00$^{\dagger}$ & 0.80$^{\dagger\circ}$ & 0.80$^{\dagger\circ}$ & Temperature & 1.00$^{\dagger}$ & 1.00$^{\dagger}$ & 1.00$^{\dagger}$ & 1.00$^{\dagger}$ \\
\bottomrule
\end{tabular}
\caption{Ordinal ordering for each of the 26 ladders. Kendall $\tau$ between the middle-rung coordinates along $\vhat$ and their true order at the fixed layer for each model (14/26 for Gemma-2-2B, 18/32 for Mistral-7B and Llama-3.1-8B, and 29/64 for Qwen2.5-32B). Ladders follow the order of Figure~\ref{fig:proj_all} (left block, then right). $^\dagger$ denotes $p<0.05$ under the exact one-sided permutation test. $^\circ$ denotes ladders for which $\tau$ decreases by more than $0.2$ after controlling for at least one of name length, frequency, alphabetical position, or first letter. With four middle rungs, significance requires perfect ordering.}
\label{tab:tau_ladder}
\end{table}

\FloatBarrier \flushbottom

\subsection{Why we use slot-1 centroids}
\label{sec:app_slots}

The centroid of a rung (Equation~\ref{eq:centroids}) averages its activation over the comparison prompts in which it appears, and every such prompt also contains a second rung and a question about which of the two ranks higher. We take the centroids from the option in slot 1 only. That option precedes its partner in the prompt, so its activation depends just on the question and on the rung's own name. No information about the partner, and hence none about the outcome of the comparison, can enter the direction built from these centroids.

The same axis is then used at both options, in slot 1 and in slot 2 (Section~\ref{sec:swap}). This is justified because the two slots arrange the rungs along nearly the same direction. At the fixed layer, the endpoint directions built from slot 1 and from slot 2 have a median cosine of $0.90$ to $0.94$, and the slot-1 axis orders the rungs read in slot 2 at a median $\tau$ of $0.69$ to $0.80$, against $0.72$ to $0.83$ on their own axis.

\begin{figure}[t]
\centering
\includegraphics[width=\textwidth]{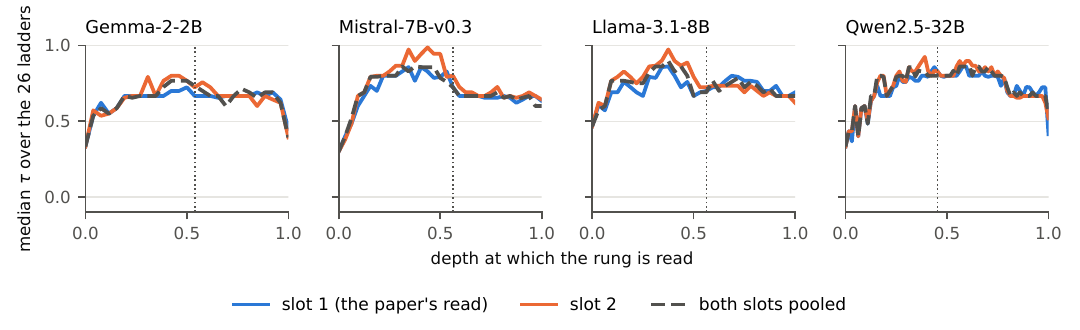}
\caption{Order of the middle rungs by depth when the centroids come from slot 1 (the paper's read), from slot 2, or from both slots pooled; medians over the 26 ladders. The dotted line marks the fixed layer.}
\label{fig:slots}
\end{figure}

The choice of slot does not drive the result. Pooling both slots, the middle rungs come out in order at a median $\tau$ of $0.73$, $0.72$, $0.69$ and $0.80$ on Gemma-2-2B, Mistral-7B, Llama-3.1-8B and Qwen2.5-32B, against $0.67$, $0.72$, $0.70$ and $0.83$ from slot 1, and Figure~\ref{fig:slots} shows that the two reads follow each other at every depth.

\subsection{Ordered axis projections for every model}
\label{sec:app_projections}

\begin{figure}[p]
\centering
\includegraphics[width=\textwidth]{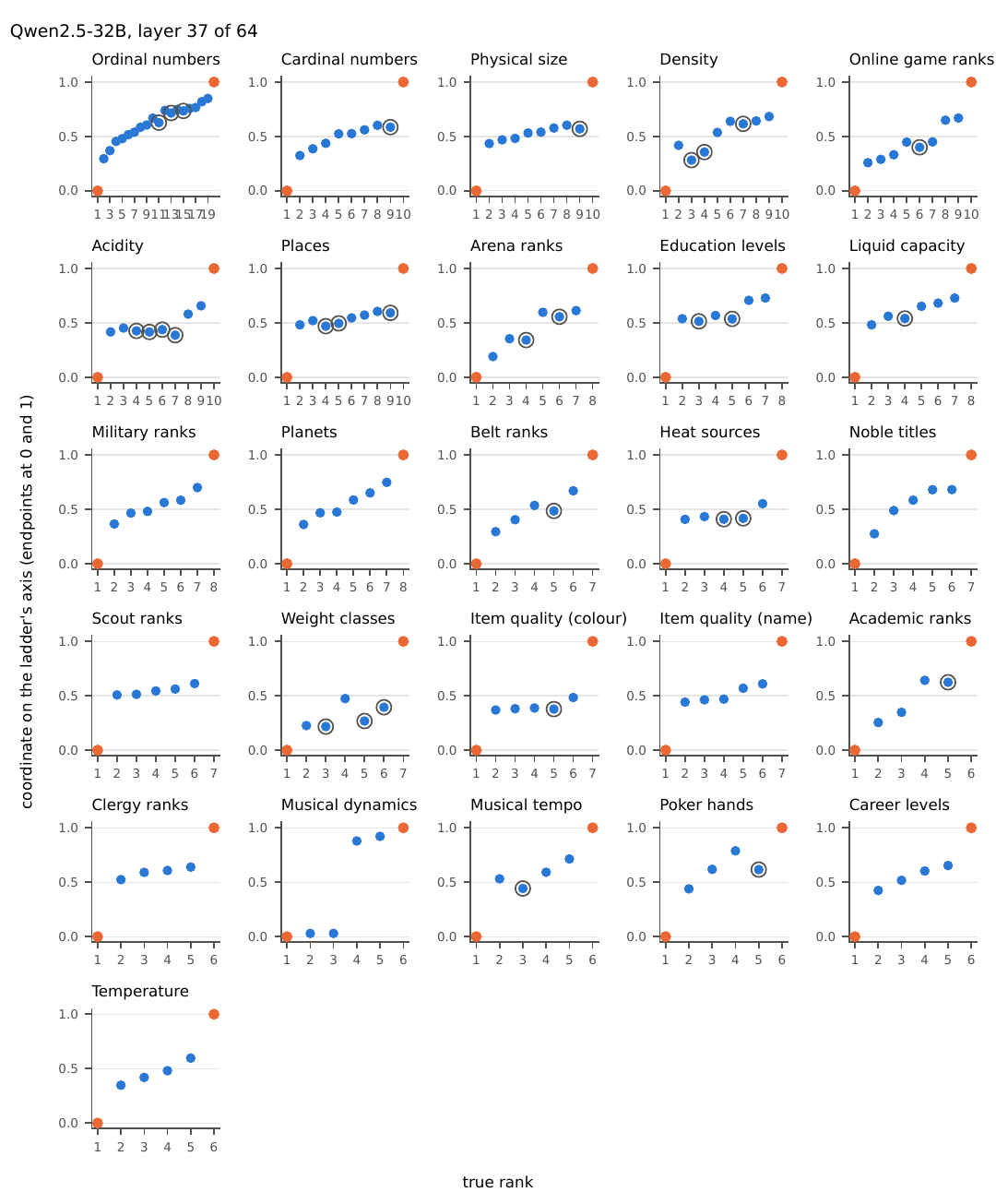}
\caption{Position of every category on the ordinal axis of its own ladder, against its true rank, for all 26 ladders on Qwen2.5-32B. The construction is the same as in Figure~\ref{fig:proj}, at layer 37 of 64, the layer chosen most often when the layer is selected on half of the ladders.}
\label{fig:proj_all}
\end{figure}

\begin{figure}[p]
\centering
\includegraphics[width=\textwidth]{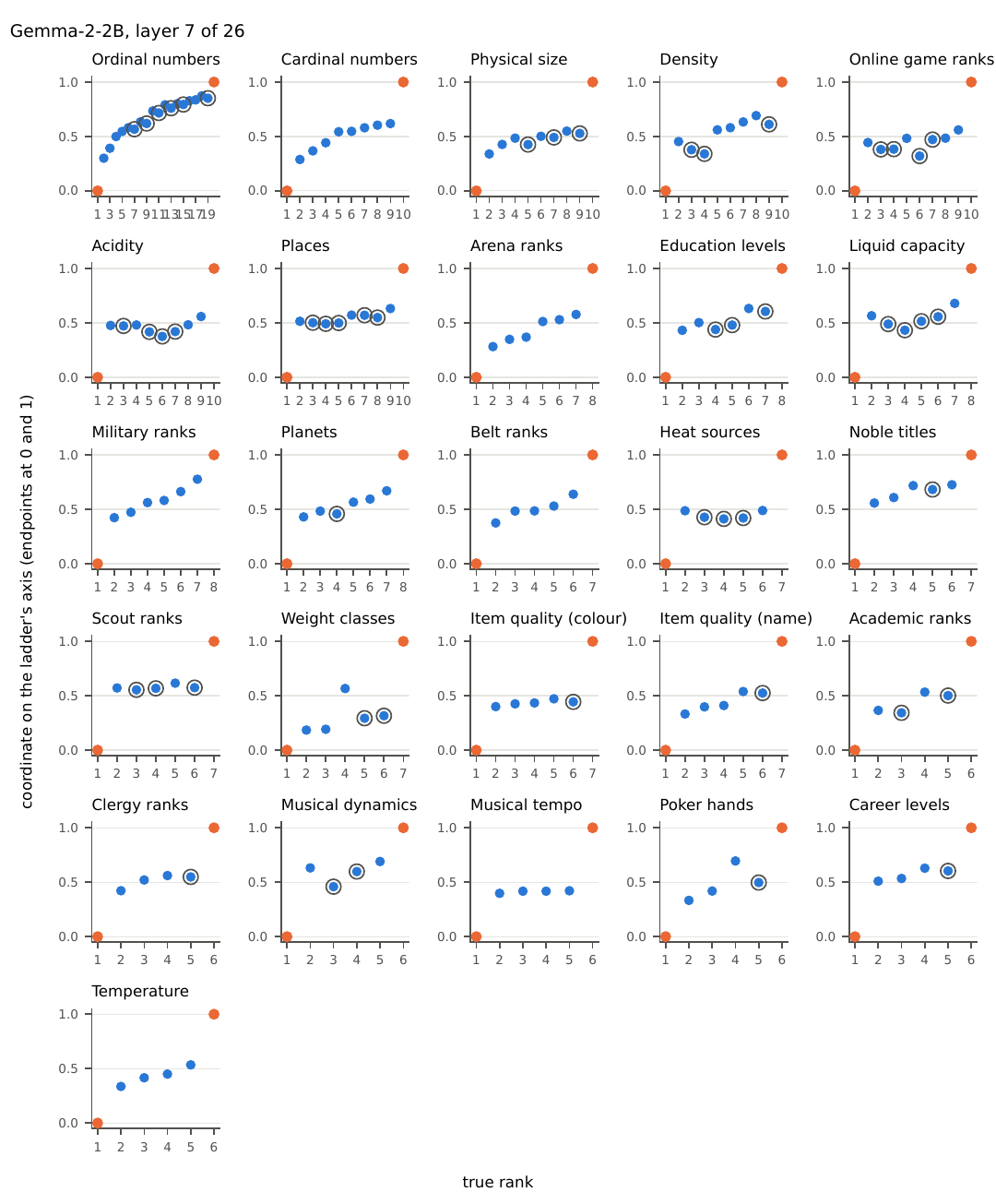}
\caption{Position of every category on the ordinal axis of its own ladder, against its true rank, for all 26 ladders on Gemma-2-2B. The construction is the same as in Figure~\ref{fig:proj}, at layer 7 of 26, the layer chosen most often when the layer is selected on half of the ladders.}
\label{fig:proj_gemma}
\end{figure}

\begin{figure}[p]
\centering
\includegraphics[width=\textwidth]{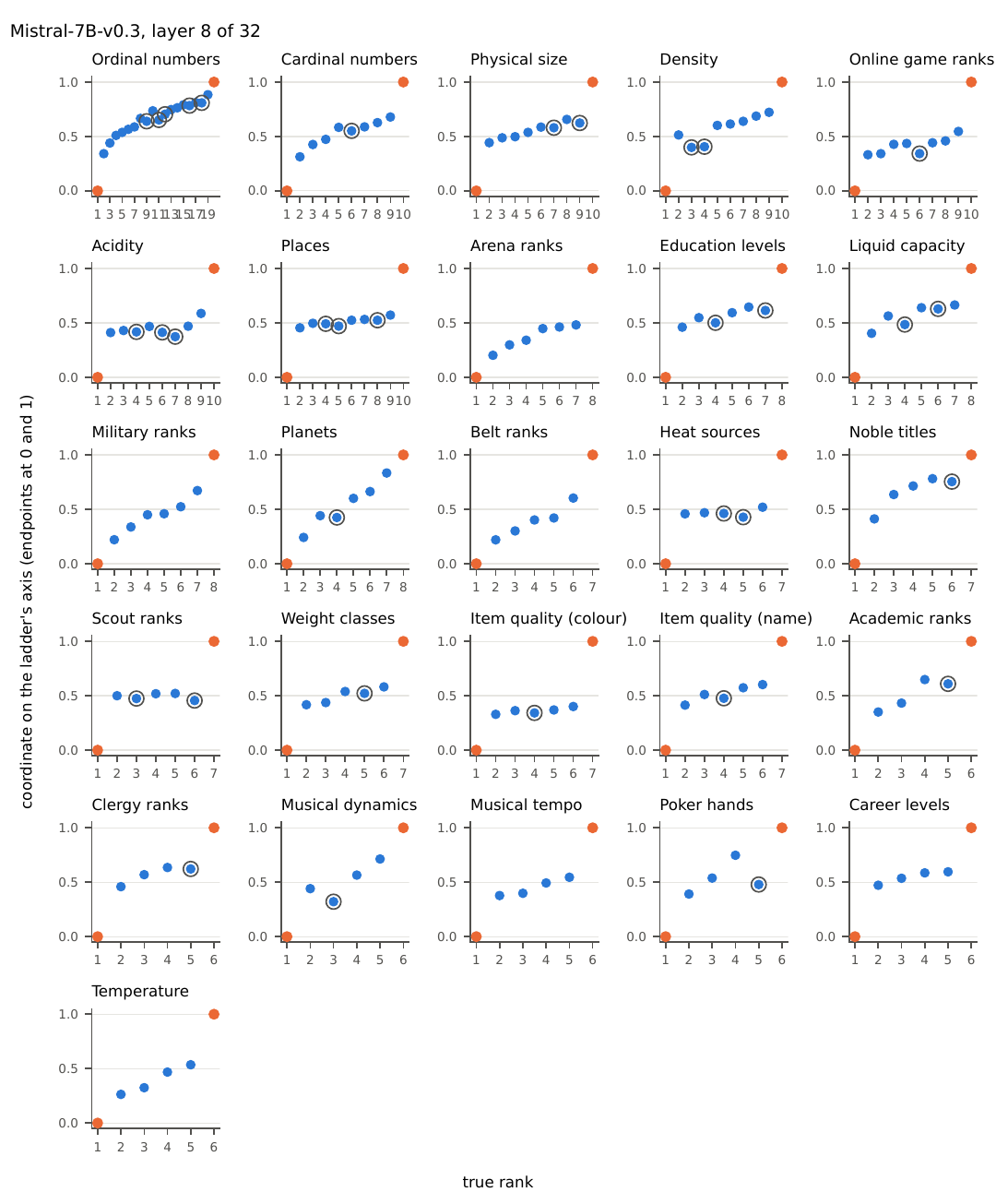}
\caption{Position of every category on the ordinal axis of its own ladder, against its true rank, for all 26 ladders on Mistral-7B-v0.3. The construction is the same as in Figure~\ref{fig:proj}, at layer 8 of 32, the layer chosen most often when the layer is selected on half of the ladders.}
\label{fig:proj_mistral}
\end{figure}

\begin{figure}[p]
\centering
\includegraphics[width=\textwidth]{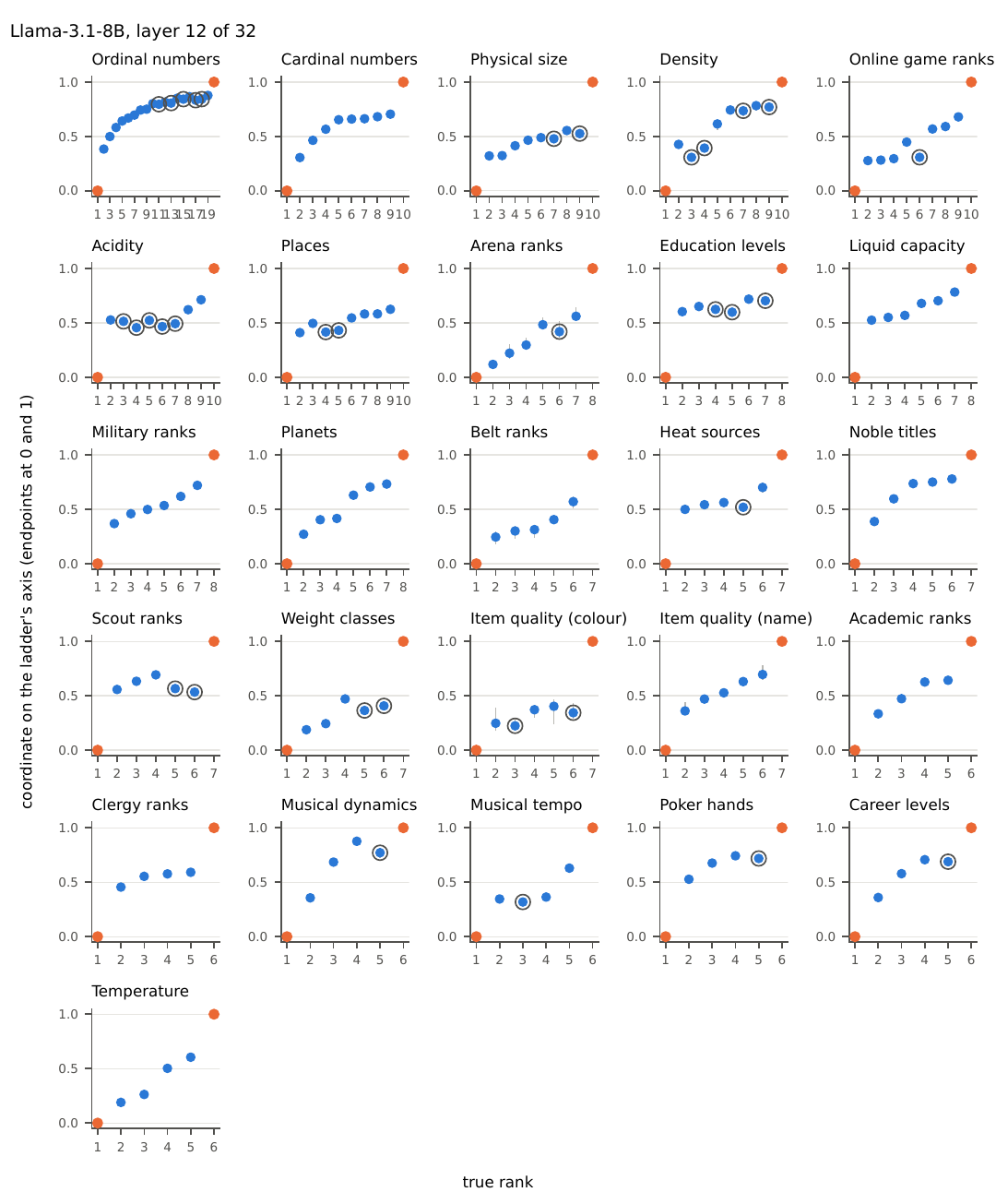}
\caption{Position of every category on the ordinal axis of its own ladder, against its true rank, for all 26 ladders on Llama-3.1-8B. The construction is the same as in Figure~\ref{fig:proj}, at layer 12 of 32, the layer chosen most often when the layer is selected on half of the ladders.}
\label{fig:proj_llama}
\end{figure}

Figure~\ref{fig:proj} in the main text shows, for eight ladders on Qwen2.5-32B, where every category falls on the axis of its own ladder. Figure~\ref{fig:proj_all} shows all 26 ladders on that model, and Figures~\ref{fig:proj_gemma} to~\ref{fig:proj_llama} show them for the other three models, with the same construction and the same held-out estimate of the axis and of the two reference points, at the layer chosen most often on half of the ladders. The arrangement is the same in the four models. The middle rungs, which play no part in building the axis, follow the order of the ladder in most ladders, and Gemma-2-2B, which cannot do the comparison task (SM~\ref{sec:app_gemma}), orders them nearly as well as the larger models.

\subsection{Non-comparison prompts}
\label{sec:app_noncomparison}

The ordinal axis also emerges when only the scale-specific meaning of each rung is expressed, without asking any explicit question about the scale.

To construct the axis without comparison prompts, we instead generate a set of contexts that express the meaning of each rung independently, without requiring the model to compare it. The prompts are paired across rungs, every rung is instantiated using the same set of prompt templates, with only the rung itself substituted. This provides multiple contexts that consistently evoke the intended meaning while ensuring that differences in the extracted activations are driven primarily by the rung rather than by the surrounding prompt.

For example, for the martial-arts belt concept, the following templates are instantiated for each belt:

\begin{quote}
\itshape The \{rung\} belt is awarded after a formal grading.\\
He trained for months to earn the \{rung\} belt.\\
In judo, the \{rung\} belt marks a level of skill.\\
She tied on her \{rung\} belt before practice.\\
Students wearing the \{rung\} belt line up first.\\
My instructor handed me the \{rung\} belt.\\
The dojo requires a \{rung\} belt for that class.\\
He was promoted to the \{rung\} belt last spring.\\
Her uniform is fastened with a \{rung\} belt.\\
The examiner approved him for the \{rung\} belt.\\
Everyone in the group holds a \{rung\} belt.\\
The club photograph shows him in a \{rung\} belt.
\end{quote}

\begin{figure}[htbp]
\centering
\includegraphics[width=\textwidth]{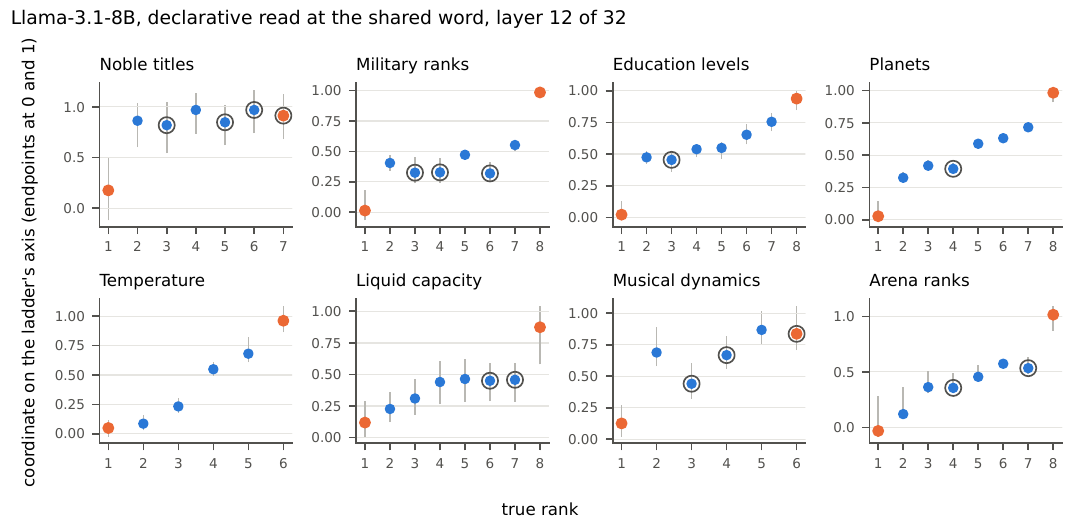}
\caption{Position of every category on the ordinal axis of its own ladder, against its true rank, for the eight ladders of Figure~\ref{fig:proj}, on Llama-3.1-8B at layer 12 of 32, the layer at which Figure~\ref{fig:proj_llama} reads this model, so that the two reads are compared at one depth. Here the centroids come from the declarative prompts above and the activation is read at the word the prompts share, not from a comparison prompt. The axis is built from the two extreme categories, shown in orange; the intermediate categories, in blue, play no part in its construction. The axis and the two reference points at $0$ and $1$ are estimated on half of the prompt templates and every category, the two extremes included, is scored on the other half; bars give the spread over 20 random halvings. A circle marks a category that falls below one ranked beneath it. For the planets the shared word is the planet name itself, and for the military ranks and the education levels it is the final word of the name, which every rung of those two ladders carries.}
\label{fig:proj_anchor}
\end{figure}

The main difference from the comparison-prompt setup is that, here, we introduce a common word in each prompt at which we read the activations. In the case of martial arts, this word is \textit{belt}. This allows us to reduce additional sources of noise, since the template is identical across rungs, whatever differs in the activation at the shared word arrives through attention from the rung token and is attributable to the rung itself. Figure~\ref{fig:proj_anchor} shows where every category falls on the axis built this way, for the eight ladders of Figure~\ref{fig:proj} on Llama-3.1-8B: the categories climb from one extreme to the other much as they do on the comparison read, although no comparison is asked for anywhere in the prompt.

\section{Details of the intervention}
\subsection{Experimental setup}
\label{sec:app_swap_design}

\paragraph{Trials.} Every pair of rungs of a ladder is asked in three surface forms, which differ in phrasing, layout and instruction wording (SM~\ref{sec:app_ladders_list}), and each pair is asked in both slot orders, so a ladder of $n$ rungs gives $3n(n-1)$ trials. A model is tested on a ladder only when it answers that ladder with an accuracy of at least $0.80$ on the trials kept by the rule below, which leaves 10 ladders on Mistral-7B, 10 on Llama-3.1-8B and 25 on Qwen2.5-32B, with no further selection.
A trial is kept only when the two answer tokens carry almost all of the model's next-token probability, $P(1) + P(2) \geq 0.95$, so that the answer is a choice between the two slot numbers and not something else. This keeps 2019 of 2514 trials on Llama-3.1-8B and 1611 of 2580 on Mistral-7B, between $0.63$ and $1.00$ of a ladder's trials on the first model and between $0.39$ and $0.90$ on the second; the number words lose the most. Qwen2.5-32B keeps every trial.
Every share reported below is a share of the kept trials the model answered correctly before the exchange, as in the main text; a trial it already had wrong cannot be reversed and is left out of the denominator.

\paragraph{The direction and where it is applied.} The axis is the endpoint direction of the ladder, built from the centroids of the option in slot 1, which precedes its partner in the prompt and so cannot depend on it (SM~\ref{sec:app_slots}). It is re-estimated at every layer, and the same axis is used at both option positions, so nothing distinguishes the two options except the coordinate the intervention gives them. The coordinates are read and written at each option's last token, where Equation~\ref{eq:mirror} exchanges them exactly. On the two ladders whose rung names end in a word that every rung shares, military ranks (``Private Miller'') and education levels (``a doctoral education''), that token is the last token of the rank word, for the read of Section~\ref{sec:read} as well as for the exchange.

\paragraph{The layer.} The effect depends on the depth at which the exchange is applied, so the layer is chosen out of sample. The rung pairs of a ladder are split at random into two halves; the layer with the largest share of reversed trials on the first half is taken, and the share is then read on the second half, whose pairs took no part in the choice. This is repeated over 200 splits, and the ladder's reported effect is the median of the held-out share over them. The layer named for a ladder is the one chosen most often over the 200 splits. The layers swept are 1 to 24 of 32 on the two 7--8B models and every second layer from 2 to 48 of 64, and layer 29, on Qwen2.5-32B. The analyses that follow the sweep, which are the controls of SM~\ref{sec:app_swap_controls} and the directions of Section~\ref{sec:geometry}, need one layer for each ladder. We find that sometimes a ladder's effect is nearly the same over several layers, in which case the layer chosen most often by the splits can be an early one that wins by a small margin. For these analyses we therefore take the deepest swept layer at which the share of reversed trials, over all rung pairs, is within $0.02$ of the ladder's largest. We prefer the deepest of these layers because Section~\ref{sec:geometry} describes the effect to first order through the gradient of the answer, a description that holds better when fewer layers separate the edit from the output (SM~\ref{sec:app_das_gradient}). SM~\ref{sec:app_das_training} repeats the analysis with margins from $0.01$ to $0.05$.

\paragraph{Random controls.} To know what an exchange of this size does when it carries no meaning, the same displacement is applied along a direction that carries none. For each ladder, 20 random directions are drawn, each scaled to the length of that trial's displacement along the axis, and each is run at every swept layer. A ladder is above its random controls when the held-out share of its exchange, the value of Table~\ref{tab:swap_reversed}, is larger than the largest share any of the 20 reaches at any layer, and a model's value is the largest over its ladders. That value is a maximum over both the seed and the depth, so it is the strictest of the natural summaries of the null.

\paragraph{Gemma-2-2B, which does not answer the comparison.}
\label{sec:app_gemma}
The fourth model is left out of the intervention because it cannot do the task it would be intervened on. Its accuracy on the comparison is at chance, with a median of $0.51$ over the 26 ladders and a range of $0.39$ to $0.67$, and the reason is a preference for one answer number that does not depend on the two rungs. In the first of the three forms it answers with the first slot on at least $95\%$ of the trials of 24 of the 26 ladders. The preference is not the same in the other two forms, and only 1 of the 26 ladders has a fixed answer in all three; the first form also never reaches the retention rule of $P(1)+P(2) \geq 0.95$, so it contributes only to the accuracy figures. When the preference is removed by scoring each pair of rungs on half the difference between its two logit gaps, the exchange reverses a median of $0.30$ of the pairs the model orders correctly, and 21 of the 26 ladders are above their random controls.

\subsection{The effect ladder by ladder}
\label{sec:app_layers}

Table~\ref{tab:swap_reversed} breaks down the intervention of Section~\ref{sec:causality} by ladder, while Table~\ref{tab:swap_effect} measures how far the same intervention moves the decision whether or not it changes the final answer.

The reversal effect is broadly distributed across the ladders rather than being driven by a small number of cases. Every tested ladder exceeds its own norm-matched random controls on Llama-3.1-8B and Qwen2.5-32B, and 9 of the 10 do on Mistral-7B, where the education levels, at $0.03$, are level with theirs. The strength of the effect nevertheless varies substantially by ladder. Conventional rankings and physical scales generally show the largest reversals, whereas number words and education levels are among the weaker cases. Thus, the median effect reported in Section~\ref{sec:causality} reflects a broad causal effect across different kinds of ordered categories, with meaningful variation in how strongly each ladder depends on the coordinate.

Table~\ref{tab:swap_effect} shows the same pattern when the intervention is measured continuously rather than only by whether it crosses the decision boundary. Across the tested ladders, the exchange lowers the probability of the correct option and moves the logit difference towards the incorrect answer on average. This includes ladders for which relatively few trials are fully reversed, showing that a low reversal rate need not mean that the coordinate has no effect on the decision. Together, the two measures show that exchanging the ordinal coordinate consistently moves the model towards the counterfactual answer, while the size of that movement varies across ladders.

\begin{table}[htbp]
\centering
\small
\setlength{\tabcolsep}{5pt}
\begin{tabular}{lccc}
\toprule
Ladder & Mistral-7B & Llama-3.1-8B & Qwen2.5-32B \\
\midrule
Ordinal numbers & 0.14$^{\ast}$ (2) & 0.11$^{\ast}$ (12) & 0.09$^{\ast}$ (32) \\
Cardinal numbers & 0.22$^{\ast}$ (1) & --- & 0.18$^{\ast}$ (4) \\
Physical size & --- & --- & 0.14$^{\ast}$ (20) \\
Density & --- & --- & 0.36$^{\ast}$ (40) \\
Online game ranks & 0.29$^{\ast}$ (6) & 0.42$^{\ast}$ (9) & 0.27$^{\ast}$ (38) \\
Acidity & --- & --- & 0.35$^{\ast}$ (38) \\
Places & --- & --- & 0.16$^{\ast}$ (32) \\
Education levels & 0.03\phantom{$^{\ast}$} (8) & 0.05$^{\ast}$ (7) & 0.05$^{\ast}$ (4) \\
Liquid capacity & 0.36$^{\ast}$ (9) & 0.35$^{\ast}$ (10) & 0.37$^{\ast}$ (24) \\
Military ranks & --- & 0.39$^{\ast}$ (7) & 0.32$^{\ast}$ (34) \\
Planets & 0.33$^{\ast}$ (9) & 0.50$^{\ast}$ (8) & 0.35$^{\ast}$ (22) \\
Belt ranks & --- & --- & 0.44$^{\ast}$ (32) \\
Heat sources & --- & --- & 0.23$^{\ast}$ (26) \\
Noble titles & 0.51$^{\ast}$ (5) & 0.30$^{\ast}$ (2) & 0.42$^{\ast}$ (20) \\
Scout ranks & --- & --- & 0.33$^{\ast}$ (8) \\
Weight classes & --- & 0.24$^{\ast}$ (8) & 0.20$^{\ast}$ (30) \\
Item quality (colour) & --- & --- & 0.39$^{\ast}$ (30) \\
Item quality (name) & --- & --- & 0.16$^{\ast}$ (2) \\
Academic ranks & --- & 0.46$^{\ast}$ (7) & 0.49$^{\ast}$ (36) \\
Clergy ranks & --- & --- & 0.46$^{\ast}$ (32) \\
Musical dynamics & --- & --- & 0.27$^{\ast}$ (20) \\
Musical tempo & --- & --- & 0.26$^{\ast}$ (30) \\
Poker hands & 0.45$^{\ast}$ (8) & --- & 0.38$^{\ast}$ (26) \\
Career levels & 0.41$^{\ast}$ (11) & 0.37$^{\ast}$ (8) & 0.38$^{\ast}$ (36) \\
Temperature & 0.24$^{\ast}$ (8) & --- & 0.24$^{\ast}$ (20) \\
\bottomrule
\end{tabular}
\caption{Share of the trials answered correctly before the exchange that it reverses, ladder by ladder, on the half of the
rung pairs that took no part in choosing the layer; in brackets, the layer taken for the analyses that follow the sweep (SM~\ref{sec:app_swap_design}). $\ast$ marks a ladder whose exchange
exceeds its own random controls, the largest share any of its 20 norm-matched random directions reaches at any layer at
which the null was run, on the same trials. A dash means the model answers that ladder with less than $0.80$ accuracy, so it is not tested on
it. Qwen2.5-32B's random directions were run at every fourth swept layer and at the reported depth rather than at every
layer, so its random controls are maximised over 8 depths and not 24.}
\label{tab:swap_reversed}
\end{table}

\begin{table}[htbp]
\centering
\footnotesize
\setlength{\tabcolsep}{4.5pt}
\begin{tabular}{lrrrrrr}
\toprule
 & \multicolumn{2}{c}{Mistral-7B} & \multicolumn{2}{c}{Llama-3.1-8B} & \multicolumn{2}{c}{Qwen2.5-32B} \\
\cmidrule(lr){2-3}\cmidrule(lr){4-5}\cmidrule(lr){6-7}
Ladder & $P$ & logit & $P$ & logit & $P$ & logit \\
\midrule
Ordinal numbers & 0.05 & 0.13 & 0.09 & 0.45 & 0.10 & 0.72 \\
Cardinal numbers & 0.08 & 0.20 & --- & --- & 0.20 & 1.61 \\
Physical size & --- & --- & --- & --- & 0.17 & 1.20 \\
Density & --- & --- & --- & --- & 0.35 & 2.54 \\
Online game ranks & 0.15 & 0.48 & 0.31 & 1.49 & 0.29 & 2.27 \\
Acidity & --- & --- & --- & --- & 0.34 & 2.33 \\
Places & --- & --- & --- & --- & 0.16 & 1.08 \\
Education levels & 0.04 & 0.18 & 0.08 & 0.53 & 0.10 & 0.88 \\
Liquid capacity & 0.15 & 0.40 & 0.30 & 1.45 & 0.37 & 2.95 \\
Military ranks & --- & --- & 0.26 & 0.85 & 0.35 & 2.95 \\
Planets & 0.32 & 1.66 & 0.43 & 2.28 & 0.36 & 2.47 \\
Belt ranks & --- & --- & --- & --- & 0.45 & 3.52 \\
Heat sources & --- & --- & --- & --- & 0.28 & 2.08 \\
Noble titles & 0.34 & 1.37 & 0.27 & 1.23 & 0.45 & 3.25 \\
Scout ranks & --- & --- & --- & --- & 0.32 & 1.92 \\
Weight classes & --- & --- & 0.23 & 1.16 & 0.29 & 2.25 \\
Item quality (colour) & --- & --- & --- & --- & 0.35 & 1.58 \\
Item quality (name) & --- & --- & --- & --- & 0.22 & 1.56 \\
Academic ranks & --- & --- & 0.40 & 2.00 & 0.53 & 3.57 \\
Clergy ranks & --- & --- & --- & --- & 0.44 & 2.99 \\
Musical dynamics & --- & --- & --- & --- & 0.35 & 3.36 \\
Musical tempo & --- & --- & --- & --- & 0.36 & 3.08 \\
Poker hands & 0.28 & 0.87 & --- & --- & 0.43 & 3.66 \\
Career levels & 0.26 & 0.90 & 0.29 & 1.44 & 0.44 & 3.41 \\
Temperature & 0.19 & 0.68 & --- & --- & 0.28 & 2.03 \\
\bottomrule
\end{tabular}
\caption{How far the exchange moves the decision on the trials it does not reverse as well as on those it does, at the
same layer as Table~\ref{tab:swap_reversed} and over the same trials, those answered correctly before the exchange. $P$ is the share of the probability of the
correct option that the exchange removes, $(P_{\text{before}} - P_{\text{after}})/P_{\text{before}}$; \emph{logit} is the fall
in the logit of the correct option minus that of the other one. Both are means over those trials, positive towards the wrong
answer. The distribution is skewed, so the median trial moves less than the mean.}
\label{tab:swap_effect}
\end{table}

\subsection{Additional controls and downstream recovery}
\label{sec:app_swap_controls}

\paragraph{The effect is specific to the option representations.} As a separate location control, we apply the same displacement at the token where the answer is read rather than at the option tokens. This intervention has almost no effect: it reverses a median of $0.02$ of correctly answered trials on Mistral-7B, $0.01$ on Llama-3.1-8B and $0.00$ on Qwen2.5-32B, and at most $0.08$ on any ladder. Thus, the effect of the coordinate exchange depends on modifying the option representations rather than merely introducing the same perturbation later in the computation.

\paragraph{The endpoint axis against directions in the rung-centroid span.}
\label{sec:app_span}
The random-direction controls in Section~\ref{sec:causality} show that the effect of exchanging the ordinal coordinate is not reproduced by arbitrary directions in the residual space. However, these controls do not establish whether the endpoint axis is special within the subspace occupied by the rung representations themselves. A random direction in the full residual space is unlikely to align with this much smaller subspace, even if several directions within it influence the model's comparisons. We therefore perform a stronger control experiment, comparing the endpoint axis $\vhat$ with one-dimensional directions sampled from the span $S$ of the centred rung centroids (SM~\ref{sec:app_das_read}).

This span has 5 to 9 dimensions for most ladders and 19 for the ordinal numbers. Consequently, some randomly sampled directions in $S$ may align substantially with $\vhat$ or with other directions carrying ordinal information. In particular, we consider the rank direction $\hat r$, obtained by fitting a linear direction to the ranks of all rung centroids (Equation~\ref{eq:rankreg}). Unlike $\vhat$, which is defined using only the endpoints, $\hat r$ uses the intermediate ranks as well. We include it as a reference for understanding the structure of the rung-centroid span, rather than as an endpoint-only alternative.

We consider three controls within $S$. First, we sample directions uniformly and match the magnitude of their coordinate exchange to that of $\vhat$. Second, we select directions whose projection variance across the rung centroids is within $10\%$ of that of $\vhat$, among random draws weighted by the variance of the centroids, which favour directions along which the centroids vary strongly. Third, we sample directions in $S$ orthogonal to $\vhat$, testing whether the remaining components of the rung-centroid span can also influence comparisons. We apply the coordinate exchange of Section~\ref{sec:causality} at the layer of each ladder, with 50 random directions per control on Mistral-7B and Llama-3.1-8B and 20 on Qwen2.5-32B. For each ladder, we average the reversal shares over the available draws and report the median and the median absolute deviation across ladders (Table~\ref{tab:span}).

\begin{table}[H]
\centering
\small
\setlength{\tabcolsep}{4pt}
\begin{tabular}{@{}lcccc@{}}
\toprule
Direction & Mistral-7B & Llama-3.1-8B & Qwen2.5-32B & $\vhat$ higher on \\
\midrule
Endpoint axis $\vhat$ & 0.33 (0.12) & 0.37 (0.06) & 0.37 (0.08) & --- \\
In $S$, same exchange magnitude & 0.06 (0.04) & 0.07 (0.02) & 0.05 (0.03) & 10/10, 10/10, 25/25 \\
In $S$, same projection variance & 0.25 (0.07) & 0.20 (0.06) & 0.15 (0.07) & 7/10, 9/10, 24/24 \\
In $S$, orthogonal to $\vhat$ & 0.04 (0.01) & 0.03 (0.00) & 0.04 (0.02) & 9/10, 10/10, 25/25 \\
Rank direction $\hat r$ & 0.58 (0.07) & 0.56 (0.08) & 0.52 (0.09) & 0/10, 0/10, 5/25 \\
\bottomrule
\end{tabular}
\caption{The exchange along $\vhat$ against directions in the span $S$ of the centred rung centroids. Share of correctly answered trials reversed, on all rung pairs at the layer of each ladder (so the values for $\vhat$ differ slightly from Table~\ref{tab:causal}, where the effect is measured on held-out pairs). Median over ladders, median absolute deviation across ladders in parentheses. The draws of each kind are averaged within each ladder first. $\vhat$ higher on: ladders on which $\vhat$ reverses more than the direction, or than the mean of its draws, on Mistral-7B, Llama-3.1-8B and Qwen2.5-32B.}
\label{tab:span}
\end{table}

Table~\ref{tab:span} shows that the endpoint axis has a substantially larger causal effect than random directions even within the low-dimensional rung-centroid span. When the exchange magnitude is matched, $\vhat$ reverses a median of $0.33$ to $0.37$ of correctly answered comparisons, compared with only $0.05$ to $0.07$ for random directions in $S$, outperforming their mean on all 45 ladders. Directions matched to $\vhat$ in projection variance come closer but still reverse fewer comparisons, a median of $0.15$ to $0.25$, and $\vhat$ outperforms them on 40 of 44 ladders. Directions orthogonal to $\vhat$ also have small average effects. The small dimensionality of $S$ means that some individual random draws align closely with $\vhat$ or with $\hat r$, and such draws can produce larger effects than the endpoint axis. Nevertheless, typical random directions within the rung-centroid span remain substantially less effective.

In contrast, $\hat r$, which is fitted using all rung centroids rather than only the endpoints, produces larger effects than $\vhat$ on every Mistral-7B and Llama-3.1-8B ladder and on 19 of the 25 Qwen2.5-32B ladders. The endpoint axis is therefore not the most causally effective direction within the rung-centroid span. Together, these results establish that $\vhat$ is distinguished from typical in-span directions, also when the exchange magnitude or the projection variance is controlled, without implying that it is the unique direction capable of influencing ordinal comparisons.

\paragraph{Later layers partially restore the edited coordinate.} The exchange is applied at a single layer, but its effect does not remain unchanged as the forward pass continues. Reading the coordinate again at later layers shows that the two options gradually move back towards their pre-intervention values. On Mistral-7B and Llama-3.1-8B, about a quarter to a third of the displacement has been restored four layers after the edit and a third to two fifths seven layers after it; Qwen2.5-32B restores the coordinate more slowly, reaching about a fifth after twelve layers. The observed reversal rate therefore understates the effect of the intervention at the layer where it is applied, because part of the exchange is subsequently overwritten. This measure is only approximate: the ordinal direction itself rotates across layers, so apparent recovery can reflect both recomputation and rotation of the representation.

\section{The ordinal axis outside pretraining}
\label{sec:app_new_orders}

The ladders studied in the main text are established orders that the models may have encountered during pretraining in different forms, including pairwise comparisons, ordered lists and tables. We do not know what the models saw or how often, so the ordinal geometry we observe could depend on the particular ways these orders appeared in the training data. Here we ask whether the same geometry appears for entirely new orders, whose relations are introduced under controlled conditions.

We construct a pool of 32 randomly generated six-letter pseudowords, chosen to split into two tokens under the Llama-3.1-8B tokeniser (on Qwen2.5-32B, 30 of the 32 words are two tokens and two are three). The words are assigned randomly to ranks, so neither their names nor their assignment provides a systematic cue to the order.

We consider two complementary settings. First, we introduce an invented hierarchy within a paragraph in the prompt, describing the relations between its ranks before asking the model to compare them. Second, we introduce new orders through fine-tuning, using the same pool of invented category names with randomly assigned ranks. Unlike the established ladders, these orders cannot have been learned during pretraining, and we control exactly which relations the model sees. In both settings, we use the geometric readout of Section~\ref{sec:read} and the coordinate exchange of Section~\ref{sec:causality}, following their evaluation procedures and controls. We ask whether, once the model can compare the new ranks, their representations are ordered along the endpoint axis and whether the model uses that coordinate to make its decisions.

\subsection{Orders given in context}
\label{sec:app_in_context}

We introduce unfamiliar orders directly in the prompt, without changing the model's weights. Each paragraph describes an invented organisation with five ranks, whose names are drawn from the pseudoword pool and randomly assigned to the ranks. It contains the four relations between adjacent ranks and one relation between the endpoints, presented in shuffled order, with the direction of each relation varied. Thus, the model must reconstruct the hierarchy from relations stated out of sequence, rather than reading the ranks from an ordered list. We generate 1,000 paragraphs per model, each followed by comparison questions covering every pair of ranks, using the three prompt forms and both option orders of the main paper. An example is:
\begin{quote}
\small In the Halimor river pilots' league, every member holds one of five ranks. A \emph{vivzer} ranks under a \emph{fosuve}. A \emph{vivzer} ranks under a \emph{feludo}. A \emph{feludo} ranks lower than a \emph{nepako}. A \emph{nepako} is below a \emph{gekame}. A \emph{gekame} ranks under a \emph{fosuve}.
\end{quote}
Here the ranks are, from lowest to highest, \emph{vivzer}, \emph{feludo}, \emph{nepako}, \emph{gekame} and \emph{fosuve}.

We evaluate Qwen2.5-32B, Llama-3.1-8B and Mistral-7B. Since our aim is to study the geometry of an unfamiliar order once the model can use it, rather than its ability to infer the order from the paragraph, we retain paragraphs on which the model answers more than 80\% of comparisons between the three intermediate ranks correctly. We then test whether the representations of these ranks are ordered along an axis constructed using only the endpoints.

Because each paragraph assigns different words to the ranks, an endpoint direction constructed from a single paragraph may reflect both ordinal position and the identities of its endpoint words. Randomly reassigning the words across paragraphs allows us to separate these contributions. We therefore split the paragraphs randomly into two halves and average the differences between the highest- and lowest-rank centroids over the first half, obtaining a pooled endpoint direction. On the retained paragraphs of the second half, whose word assignments were not used to construct the direction, we project the three intermediate-rank centroids onto it and measure Kendall's $\tau$. We select the readout layer on separate random splits, following Section~\ref{sec:read}, and repeat the evaluation across random splits. We also apply the coordinate exchange of Section~\ref{sec:causality} to test whether the pooled direction causally influences comparisons between ranks introduced only in context.

\begin{table}[H]
\centering
\small
\caption{Invented hierarchies introduced in context. $N$ is the number of paragraphs retained out of 1,000. Middle pairs denotes accuracy on comparisons between the three intermediate ranks among retained paragraphs. Kendall's $\tau$ is evaluated on intermediate ranks along the pooled endpoint direction, over all paragraphs and over retained paragraphs (median and 5--95\% range across splits). Exchange is the share of initially correct trials reversed by exchanging the pooled ordinal coordinate, evaluated on retained paragraphs and all rank pairs; random directions with matched displacements reverse at most 0.02.}
\label{tab:in_context}
\begin{tabular}{lccccc}
\toprule
Relations & $N$ & Middle pairs & $\tau$, all & $\tau$, retained & Exchange \\
\midrule
Shuffled, Qwen2.5-32B  & 422/1000 & $>0.80$ & 0.37 & 0.75 [0.70, 0.80] & 0.24 \\
Shuffled, Llama-3.1-8B & 164/1000 & $>0.80$ & 0.09 & 0.74 [0.67, 0.81] & 0.18 \\
Shuffled, Mistral-7B   & 42/1000  & $>0.80$ & 0.17 & 0.67 [0.33, 0.80] & 0.12 \\
\bottomrule
\end{tabular}
\end{table}

Table~\ref{tab:in_context} shows that the intermediate ranks are substantially ordered along the pooled endpoint direction on paragraphs where the model successfully compares them. The held-out Kendall's $\tau$ reaches 0.75 on Qwen2.5-32B, 0.74 on Llama-3.1-8B and 0.67 on Mistral-7B, exceeding the corresponding shuffled-rank null distributions, whose 95th percentiles are at most 0.17. However, the models differ in how often they recover the unfamiliar hierarchy. Qwen satisfies the behavioral criterion on 422 of 1,000 paragraphs, compared with 164 for Llama and 42 for Mistral. On paragraphs that do not satisfy this criterion, the intermediate ranks show little or no ordering along the axis, with mean $\tau$ of 0.08, $-0.04$ and 0.11, respectively. This also explains the substantially weaker geometric results when all paragraphs are included.

Having established that the pooled endpoint direction orders the intermediate ranks on retained paragraphs, we next test whether this coordinate influences the model's comparisons. Exchanging it reverses 0.24, 0.18 and 0.12 of correctly answered comparisons on Qwen, Llama and Mistral, respectively, compared with at most 0.02 for random directions with matched displacements. The effects are smaller than those observed for established ladders, and particularly few paragraphs satisfy the behavioral criterion on Mistral. Nevertheless, these results show that models can represent the ranks of unfamiliar categories along an endpoint-defined direction and use this coordinate in comparisons, even when the hierarchy is introduced only through relations presented out of sequence. Because the pooled direction is constructed across paragraphs with independently assigned names, it captures a component of ordinal structure that generalizes across category identities, rather than an axis specific to the words of a single paragraph.

\subsection{Orders learned through fine-tuning}
\label{sec:app_finetuning}

We construct four ladders of eight ranks each, representing invented organisations and classification systems, each using eight words of the pool, with their assignment to ranks redrawn across data seeds.

We fine-tune Llama-3.1-8B and Qwen2.5-32B using LoRA on a subset of the pairwise relations in each ladder. The model is trained on half of the 28 possible unordered pairs, namely the seven adjacent pairs and seven non-adjacent ones. These are selected so that each rank appears in three or four trained pairs, and the pair of endpoints is always excluded. Each trained relation appears both in declarative sentences describing the order and in comparison questions, using both option orders and both higher- and lower-rank questions. Neutral sentences mentioning individual ranks are added to give every rank the same number of mentions in the training data. No training example, including the neutral sentences, mentions both ranks of an untrained pair. We use rank-16 LoRA adapters on all attention and MLP projections, training for 4,000 steps with a learning rate of $3\times10^{-4}$.

We evaluate generalization on the 14 pairs excluded from fine-tuning, including the pair of the two endpoints, using the three comparison prompt forms of the main paper. Form C was never used during training. Since our aim is to study the geometry of an order once the model can use it, rather than how reliably fine-tuning teaches it, we retain each fine-tuned run and ladder on which the model answers more than 80\% of these unseen comparisons correctly across the three prompt forms, and performs above chance in each form.

For these retained cases, we construct the endpoint axis exactly as in Section~\ref{sec:axis} and measure Kendall's $\tau$ over the six intermediate ranks at the readout layers selected in the main paper (layer 12 for Llama-3.1-8B and layer 37 for Qwen2.5-32B), without selecting new layers on the invented ladders. We also apply the coordinate exchange of Section~\ref{sec:swap}, choosing the intervention layer by the pair split of SM~\ref{sec:app_swap_design} and comparing its effect against the same norm-matched random directions. As in the main paper, we measure reversals on trials that satisfy the retention rule and were answered correctly before the intervention.

\begin{table}[H]
\centering
\small
\caption{Nonce-word ladders learned through fine-tuning, on the runs and ladders that generalize to the unseen pairs (16 of 36 on Llama-3.1-8B, 12 of 12 on Qwen2.5-32B). Unseen pairs: share of comparisons of the 14 pairs never trained answered correctly, over the three forms; median, minimum in parentheses. $\tau$: Kendall's $\tau$ of the six intermediate ranks on the endpoint axis at the readout layer, in the base model on the same words and ladders and after fine-tuning; median, range in brackets. Exchange: share of correctly answered trials reversed on the held-out half of the pair split; median, range in brackets. Random directions reverse at most 0.02.}
\label{tab:finetuning}
\begin{tabular}{lcccc}
\toprule
Model & Unseen pairs & $\tau$ before & $\tau$ after & Exchange \\
\midrule
Llama-3.1-8B & 1.00 (0.93) & $-0.13$ [$-1.00$, $0.73$] & 1.00 [0.60, 1.00] & 0.52 [0.32, 0.70] \\
Qwen2.5-32B  & 1.00 (1.00) & $-0.33$ [$-0.73$, $0.07$] & 1.00 [0.73, 1.00] & 0.21 [0.11, 0.27] \\
\bottomrule
\end{tabular}
\end{table}

Table~\ref{tab:finetuning} reports the results for the fine-tuned runs and ladders that generalize to unseen comparisons. On both Llama-3.1-8B and Qwen2.5-32B, the median share of unseen comparisons answered correctly is 1.00. Before fine-tuning, the endpoint axis does not recover the order of the invented ranks, with median Kendall's $\tau$ of $-0.13$ and $-0.33$, respectively. After fine-tuning, the six intermediate ranks lie along the endpoint axis in nearly their correct order, with median $\tau$ of 1.00 on both models. Crucially, the models were never shown the complete ordering as a list or table, nor were they trained to compare the two endpoints. They learned from a controlled subset of pairwise relations, with half of the possible comparisons withheld. The ordinal geometry of Section~\ref{sec:read} therefore also appears for newly learned orders, without requiring the complete or uncontrolled exposure that may have occurred during pretraining.

We next test whether the endpoint coordinate influences comparisons of these newly learned ranks. Exchanging it reverses a median of 0.52 of correctly answered trials on Llama-3.1-8B and 0.21 on Qwen2.5-32B, compared with at most 0.02 for norm-matched random directions. The smaller effect on Qwen comes primarily from comparisons involving one of the endpoints, and the selected intervention layers are relatively early (layers 4--16). Thus, although both models develop an endpoint axis that orders the intermediate ranks, the evidence that this coordinate is used throughout the hierarchy is stronger on Llama than on Qwen. Together, the geometric and causal results show that an ordinal axis can arise for newly learned categorical orders, even when their relations are introduced through a controlled subset of pairwise comparisons rather than encountered during pretraining.

\section{Additional analyses}
\label{sec:app_additional}

\subsection{A shared ordinal axis across ladders}
\label{sec:app_shared}

The differences in the positions of intermediate rungs across ladders (Figure~\ref{fig:proj}) raise the question of whether ordered categories share a common ordinal representation or are represented along separate directions. To investigate this, we compare the endpoint axes across ladders and test whether a direction constructed from other ladders can recover the ordering and influence comparisons of a held-out ladder.

At a given layer, the endpoint axes of different ladders are nearly orthogonal, with median pairwise cosine similarities of 0.01--0.08 across models. Nevertheless, most pairs have positive cosine similarity, suggesting a small shared component. We test this by averaging the unit endpoint axes of the other 25 ladders and evaluating the resulting direction on the held-out ladder. Since the axes must be averaged at the same layer, we use the layer most frequently selected by the out-of-sample procedure of Section~\ref{sec:read}, rather than selecting a separate layer for each split. At this common readout layer, the shared direction orders the held-out intermediate rungs with median Kendall's $\tau$ of 0.46, 0.65, 0.71 and 0.67 on Gemma-2-2B, Mistral-7B, Llama-3.1-8B and Qwen2.5-32B, respectively, compared with 0.00--0.22 using untrained weights. These values are lower than those obtained with each ladder's own endpoint axis at the same layer (0.67, 0.80, 0.86 and 0.86), but show that part of the learned ordinal ordering generalizes across categories.

We next test whether the shared direction also influences comparisons. For each trial, we take the displacements used in the ladder-specific coordinate exchange and apply them along the shared direction instead. As a control, we average the other ladders' axes after independently randomizing their signs, removing their consistent alignment while preserving their directions and the intervention magnitudes. This intervention reverses a median of 0.41 and 0.17 of correctly answered comparisons on Llama-3.1-8B and Qwen2.5-32B, respectively, compared with 0.21 and 0.04 for the random-sign controls. On Mistral-7B, the effect is similar to the control (0.13 versus 0.11). For reference, the ladder-specific coordinate exchange reverses 0.36 and 0.32 on Llama-3.1-8B and Qwen2.5-32B, respectively (Table~\ref{tab:causal}).

Although the shared-direction intervention can be effective, the rungs' natural spacing along this direction is only 13--18\% of their spacing along the ladder-specific axis. Applying the ladder-specific displacements therefore moves the representations much farther along the shared direction than their naturally occurring differences. The results thus indicate that the models' comparisons can be sensitive to a direction shared across categories, even though ordinal information is more strongly separated along ladder-specific axes. This distinction between where information is represented and where an intervention affects the answer is consistent with the read/write decomposition of Section~\ref{sec:geometry}.

\subsection{Number of rungs and distance between rungs}
\label{sec:app_rungs_distance}

Since the ordinal axis is constructed from only the two endpoints, we ask whether it becomes less effective as the number of intermediate rungs increases. The 26 ladders contain between 6 and 20 rungs. We find no significant relationship between ladder length and the ordering of intermediate rungs along the axis (Spearman correlation between the number of rungs and held-out Kendall's $\tau$ of $-0.01$ to $0.17$ across models). The causal effect, however, shows a different pattern. The share of answers reversed by the coordinate exchange tends to decrease with ladder length, with correlations of $-0.29$, $-0.60$ and $-0.54$ on Llama-3.1-8B, Mistral-7B and Qwen2.5-32B, respectively, although only the last is statistically significant.

The effect also grows with the ordinal distance between the two compared rungs. The exchange reverses $0.13$--$0.15$ of correctly answered trials for pairs separated by at most one fifth of the ladder, compared with $0.65$--$0.79$ for pairs separated by more than four fifths.

\section{The trained mediator}
\label{sec:app_das}
\subsection{The trained direction and evaluation protocol}
\label{sec:app_das_training}

Section~\ref{sec:geometry} uses a one-dimensional distributed alignment search (DAS) direction \citep{geiger2024das} as an optimized causal reference for the endpoint direction $\vhat$. At the layer taken for each ladder after the sweep (SM~\ref{sec:app_swap_design}), we freeze the model and optimize a unit direction $u$ so that interchanging the two options' coordinates along $u$ makes the model give the answer corresponding to the exchanged prompt. The intervention itself is the same throughout Section~\ref{sec:geometry} and is defined formally in Equation~\ref{eq:interchange}. We optimize $u$ from three random initializations for 150 Adam steps with learning rate $0.05$.

The analysis uses every ladder of the causal set, 10 on Llama-3.1-8B and 25 on Qwen2.5-32B, and 9 of the 10 on Mistral-7B. The ladder left out is the cardinal numbers on Mistral-7B, which answers only 17 of its trials in the two fitting forms with a slot number, too few to fit a direction. To test whether the learned direction generalizes beyond the prompts on which it is optimized, the results reported in Section~\ref{sec:geometry} fit the direction on two surface forms and evaluate it on the third, which takes no part in training. The same split is used for the training-free directions against which $u$ is compared.

Table~\ref{tab:das} gives both the causal effect and the geometry of these directions. The first part compares $u$ with the endpoint direction $\vhat$, rank- and gradient-based directions, their combinations, and random controls, all under the same held-out interchange. The second part decomposes the trained direction relative to the centroid space and measures how its in-span and out-of-span components align with the ordinal representation and with the answer gradient. These quantities are developed in the following subsections.

The results do not depend on the margin of $0.02$ that fixes the layer (SM~\ref{sec:app_swap_design}). We repeated the analysis with margins of $0.01$, $0.03$, $0.04$ and $0.05$, under which the layer changes on 1 to 4 of the ladders on each of the two smaller models and on 6 to 15 of the 25 on Qwen2.5-32B. Over the five margins the trained direction reverses a median of $0.95$ to $0.97$ of the held-out trials on Llama-3.1-8B and $1.00$ on the other two models, and the endpoint direction $0.30$ to $0.33$, $0.34$ to $0.36$ and $0.31$ to $0.35$ on Llama-3.1-8B, Mistral-7B and Qwen2.5-32B. The endpoint direction plus the gradient's out-of-span part gives $0.70$ to $0.82$, $0.80$ and $0.65$ to $0.72$, and the closed-form optimum $0.83$ to $0.89$, $0.87$ to $0.89$ and $0.68$ to $0.69$.

\subsection{What an interchange can read}
\label{sec:app_das_read}

\begin{figure}[t]
\centering
\begin{tikzpicture}[
  every node/.style={font=\small},
  tok/.style={draw, rounded corners=2pt, minimum height=6.5mm, inner sep=3pt},
  opt/.style={tok, fill=blue!12},
  ans/.style={tok, fill=orange!18},
  arr/.style={-{Stealth[length=2mm]}, thick},
  ich/.style={-{Stealth[length=2mm]}, thick, blue!60!black},
  grad/.style={-{Stealth[length=2mm]}, thick, dashed, red!70!black}]
\node[anchor=east] at (0.9,0) {\textbf{trial}};
\node[tok] (q1) at (3.3,0) {Which is farther from the Sun?};
\node[tok] (n1a) at (6.1,0) {1.};
\node[opt] (a) at (7.2,0) {Mars};
\node[tok] (n1b) at (8.45,0) {2.};
\node[opt] (b) at (9.7,0) {Jupiter};
\node[ans] (ans1) at (11.75,0) {Answer:};
\node (ha) at (7.2,-1.3) {$h_a$};
\node (hb) at (9.7,-1.3) {$h_b$};
\draw[arr] (a.south) -- (ha.north);
\draw[arr] (b.south) -- (hb.north);
\node (L) at (11.75,1.7) {$L_1 - L_2$};
\draw[arr] (ans1.north) -- (L.south);
\draw[grad] (L.west) .. controls (9.8,1.9) and (7.8,1.8) .. (a.north) node[pos=0.3, above] {$\nabla_a = \partial(L_1 - L_2)/\partial h_a$};
\draw[grad] (L.south west) .. controls (10.8,0.9) and (10.2,0.9) .. (b.north) node[pos=0.45, below right=-2pt] {$\nabla_b$};
\node[anchor=east] at (0.9,-4.9) {\textbf{mirror}};
\node[tok] (q2) at (3.3,-4.9) {Which is farther from the Sun?};
\node[tok] (n2a) at (6.1,-4.9) {1.};
\node[opt] (bt) at (7.2,-4.9) {Jupiter};
\node[tok] (n2b) at (8.45,-4.9) {2.};
\node[opt] (at) at (9.7,-4.9) {Mars};
\node[ans] (ans2) at (11.75,-4.9) {Answer:};
\node (hta) at (7.2,-3.6) {$\tilde h_a$};
\node (htb) at (9.7,-3.6) {$\tilde h_b$};
\draw[arr] (bt.north) -- (hta.south);
\draw[arr] (at.north) -- (htb.south);
\draw[ich] (hta.north) -- (ha.south);
\node[blue!60!black, anchor=east, align=right] at (6.8,-2.45) {$z_a \leftarrow \tilde z_a$\\[-1pt] along $d$};
\draw[ich] (htb.north) -- (hb.south);
\node[blue!60!black, anchor=west, align=left] at (10.1,-2.45) {$z_b \leftarrow \tilde z_b$\\[-1pt] along $d$};
\node[align=center, gray] at (3.3,-2.45) {same words before\\ each option position};
\end{tikzpicture}
\caption{The activations used in Section~\ref{sec:geometry}, on one trial of the planets ladder. $h_a$ and $h_b$ are the residual stream at the two option tokens of the trial, at the input of the chosen layer; $\tilde h_a$ and $\tilde h_b$ are the residual stream at the same two positions of the mirror prompt, which lists the same options in the other order, so that the position of $a$ now holds $b$. The interchange (Equation~\ref{eq:interchange}, blue) gives each option, along the direction $d$, the coordinate that the other option has at that position in the mirror, and leaves every other direction untouched. The gradients $\nabla_a$ and $\nabla_b$ (red) are those of the answer's logit difference with respect to the two option activations of the trial, from one backward pass.}
\label{fig:vectors}
\end{figure}
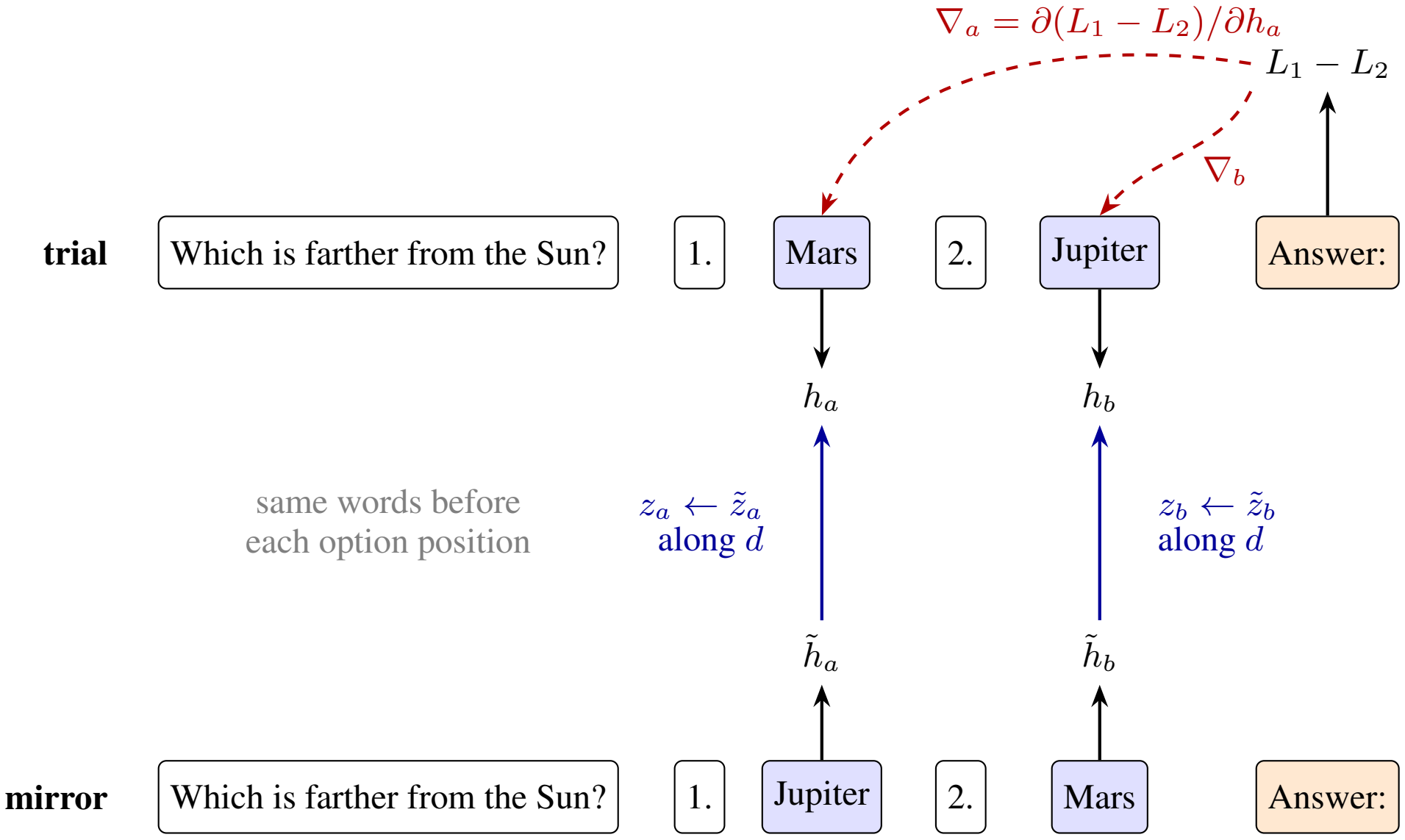

Section~\ref{sec:swap} defines the coordinate exchange along the ordinal direction $\vhat$. Here we use the same intervention for an arbitrary unit direction $d$. Let $h_a = h[p_a]$ and $h_b = h[p_b]$ denote the residual-stream activations at the two option positions of a trial, and let $\tilde h_a$ and $\tilde h_b$ denote the activations at the same positions in the exchanged prompt. Their coordinates along $d$ are
\begin{equation}
\label{eq:coords}
z_a = \langle h_a,d\rangle,
\qquad
z_b = \langle h_b,d\rangle,
\qquad
\tilde z_a = \langle \tilde h_a,d\rangle,
\qquad
\tilde z_b = \langle \tilde h_b,d\rangle .
\end{equation}
The corresponding interchange is
\begin{equation}
\label{eq:interchange}
h_a \leftarrow h_a + (\tilde z_a-z_a)d,
\qquad
h_b \leftarrow h_b + (\tilde z_b-z_b)d .
\end{equation}
Equation~\ref{eq:interchange} is therefore exactly the intervention of Equation~\ref{eq:mirror}, with $\vhat$ replaced by a general direction $d$. Figure~\ref{fig:vectors} summarizes the four activations involved.

To characterize what this intervention can read, let
\[
S = \operatorname{span}\{c_i-\bar c\}
\]
be the subspace spanned by the centred rung centroids, and let $P_S$ denote the orthogonal projection onto $S$. Write the two activations at position $p_a$ as
\[
h_a = c_a + e_a, \qquad \tilde h_a = c_b + \tilde e_a,
\]
where $e_a$ and $\tilde e_a$ contain the trial-specific deviations from the corresponding rung centroids. Their difference is then
\begin{equation}
\label{eq:read}
\tilde h_a-h_a
=
(c_b-c_a)+(\tilde e_a-e_a),
\end{equation}
and hence the coordinate transferred by an interchange along $d$ is
\begin{equation}
\label{eq:read_projection}
\tilde z_a-z_a
=
\langle c_b-c_a,\,P_Sd\rangle
+
\langle \tilde e_a-e_a,\,d\rangle .
\end{equation}

The first term contains the difference between the two rungs and lies entirely in $S$ by construction. Thus, apart from the residual term, the amount an interchange reads from $d$ depends only on its component inside the centroid space. A direction orthogonal to $S$ cannot distinguish the rung centroids and therefore has essentially no coordinate to exchange. Empirically, this residual is small. For instance, on the planets ladder of Llama-3.1-8B, the root-mean-square difference between the exchanged activations is $2.8$ along $\vhat$ but only $0.02$ along $u_\perp$ and $0.01$ along a random direction orthogonal to $S$. This is the sense in which $u_\perp$ can contribute strongly to writing an intervention while reading essentially nothing from the two rungs.

\subsection{The answer gradient and the first-order model}
\label{sec:app_das_gradient}

We next characterize how strongly the answer responds to the displacement written by the interchange. Let
\[
L = L_1 - L_2
\]
be the difference between the logits of the two answer slots, and define
\[
\nabla_a = \frac{\partial L}{\partial h_a}, \qquad \nabla_b = \frac{\partial L}{\partial h_b}.
\]
These gradients are computed on each trial by a single backward pass with the model weights frozen. For small perturbations $\delta_a$ and $\delta_b$ of the two option activations,
\begin{equation}
\label{eq:local_gradient}
\Delta L
\approx
\langle \nabla_a,\delta_a\rangle
+
\langle \nabla_b,\delta_b\rangle .
\end{equation}
Under the interchange of Equation~\ref{eq:interchange}, $\delta_a=(\tilde z_a-z_a)d$ and $\delta_b=(\tilde z_b-z_b)d$, so
\begin{equation}
\label{eq:interchange_firstorder}
\Delta L
\approx
(\tilde z_a-z_a)\langle\nabla_a,d\rangle
+
(\tilde z_b-z_b)\langle\nabla_b,d\rangle .
\end{equation}

Up to the residual terms in Equation~\ref{eq:read_projection}, and because the directions built from the two slots are nearly parallel (SM~\ref{sec:app_slots}), exchanging the two rungs produces opposite coordinate changes at the two option positions, $\tilde z_b-z_b \approx -(\tilde z_a-z_a)$. Equation~\ref{eq:interchange_firstorder} therefore becomes
\begin{equation}
\label{eq:read_times_write}
\Delta L
\approx
\langle \tilde h_a-h_a,d\rangle\,
\langle \nabla_a-\nabla_b,d\rangle .
\end{equation}
The two factors have different roles. The first is what the direction can \emph{read} from the difference between the rungs; as shown in Section~\ref{sec:app_das_read}, it comes almost entirely from the component of $d$ inside the centroid space $S$. The second is how strongly the downstream answer responds to a displacement along $d$.

To summarize this answer sensitivity across trials, we define
\begin{equation}
\label{eq:grad}
\gamma
=
\frac{1}{N}
\sum_{t=1}^{N}
\big(\nabla_a-\nabla_b\big)_t,
\qquad
\hat\gamma_\perp
=
\frac{(I-P_S)\gamma}
{\lVert(I-P_S)\gamma\rVert},
\end{equation}
where the average is over the $N$ trials of the two fitting surface forms. We orient $\gamma$ so that $\langle\gamma,\hat r\rangle>0$, with $\hat r$ the rank direction of Equation~\ref{eq:rankreg}. This construction uses only the model's two answer logits and not the correct answer. Averaging the second factor of Equation~\ref{eq:read_times_write} gives the first-order picture used in Section~\ref{sec:geometry}: an interchange is effective when a direction both reads a difference between the rungs and points along a direction to which the answer is sensitive.

These two requirements occupy largely different parts of the residual stream. Only one to two percent of the squared norm of $\gamma$ lies inside $S$, whereas the rung differences of Section~\ref{sec:app_das_read} lie almost entirely inside it. Correspondingly, the out-of-span gradient $\hat\gamma_\perp$ aligns strongly with the trained direction's out-of-span component $u_\perp$, with median cosine similarities of $0.80$, $0.81$, and $0.68$ on Llama-3.1-8B, Mistral-7B, and Qwen2.5-32B, respectively, compared with $0.01$ for random out-of-span directions. The lower value on Qwen2.5-32B comes from the ladders whose layer is early. Over the 17 ladders at layer 22 or deeper the median cosine is $0.77$ and the gradient used alone reverses $0.17$ of the trials, against $0.40$ and $0.00$ over the 8 ladders at layer 20 or earlier. The gradient estimated on the held-out surface form remains close to the one estimated on the fitting forms, with cosine similarities between $0.72$ and $0.80$. Thus, $u_\perp$ points along a direction that carries essentially no rung difference to read, but along which the downstream answer is highly sensitive.

\subsection{Reading and writing can be separated}
\label{sec:app_das_readwrite}

The first-order model suggests that a direction need not read and write through the same component. We test this directly by separating the direction used to measure the coordinate from the direction along which the resulting displacement is written. We continue to read along the trained direction $u$, but write the exchanged scalar along an arbitrary vector $w$:
\begin{equation}
\label{eq:readwrite}
h_a \leftarrow h_a + (\tilde z_a-z_a)\,w,
\qquad
h_b \leftarrow h_b + (\tilde z_b-z_b)\,w,
\qquad
z_a=\langle h_a,u\rangle,
\quad
\tilde z_a=\langle \tilde h_a,u\rangle .
\end{equation}
Setting $w=u$ recovers the ordinary interchange of Equation~\ref{eq:interchange}. By Section~\ref{sec:app_das_read}, however, the scalar $\tilde z_a-z_a$ is determined almost entirely by the in-span component $u_{\parallel}$, because $u_{\perp}$ carries essentially no rung difference to read. Equation~\ref{eq:readwrite} therefore lets us hold the read fixed while asking which part of $u$ is responsible for writing the change to the downstream computation.

Table~\ref{tab:readwrite} shows a sharp asymmetry. Reading along the full trained direction but writing only along its out-of-span component, $w=u_{\perp}$, preserves almost all of the trained direction's effect: the reversal rates are $0.87$, $0.93$, and $0.98$, compared with $0.97$, $1.00$, and $1.00$ when both reading and writing use $u$. In contrast, writing only along the in-span component, $w=u_{\parallel}$, reduces the effect to $0.09$, $0.15$, and $0.06$. Thus, the component of $u$ that contains the rung information is not the component through which the intervention most effectively changes the answer.

The out-of-span effect is also direction-specific. Replacing $u_{\perp}$ by a random direction outside $S$ of the same norm reduces the reversal rate to $0.17$, $0.17$, and $0.05$, and writing only along such a random direction has essentially no effect. Conversely, the answer gradient used as both the read and write direction is also weak, because although the answer is sensitive along it, there is little rung difference to read there. These controls separate the two requirements of the interchange: the coordinate is read from the centroid space, while its most effective write is along a particular direction outside that space.

Finally, exchanging all coordinates in the centroid space at once still falls short of the trained one-dimensional direction, reversing $0.57$, $0.82$ and $0.90$ of held-out trials. The additional power of $u$ therefore does not come simply from recovering more of the rung geometry inside $S$; it comes from combining that readable variation with an out-of-span direction that efficiently steers the answer.

\subsection{Approximating the trained direction without training}
\label{sec:app_das_approx}

Sections~\ref{sec:app_das_read}--\ref{sec:app_das_readwrite} suggest a simple interpretation of the trained direction: its component inside the centroid space reads which rung is present, while its component outside that space points towards a direction to which the answer is highly sensitive. This suggests that much of $u$ should be recoverable directly from these two ingredients, without optimizing an intervention.

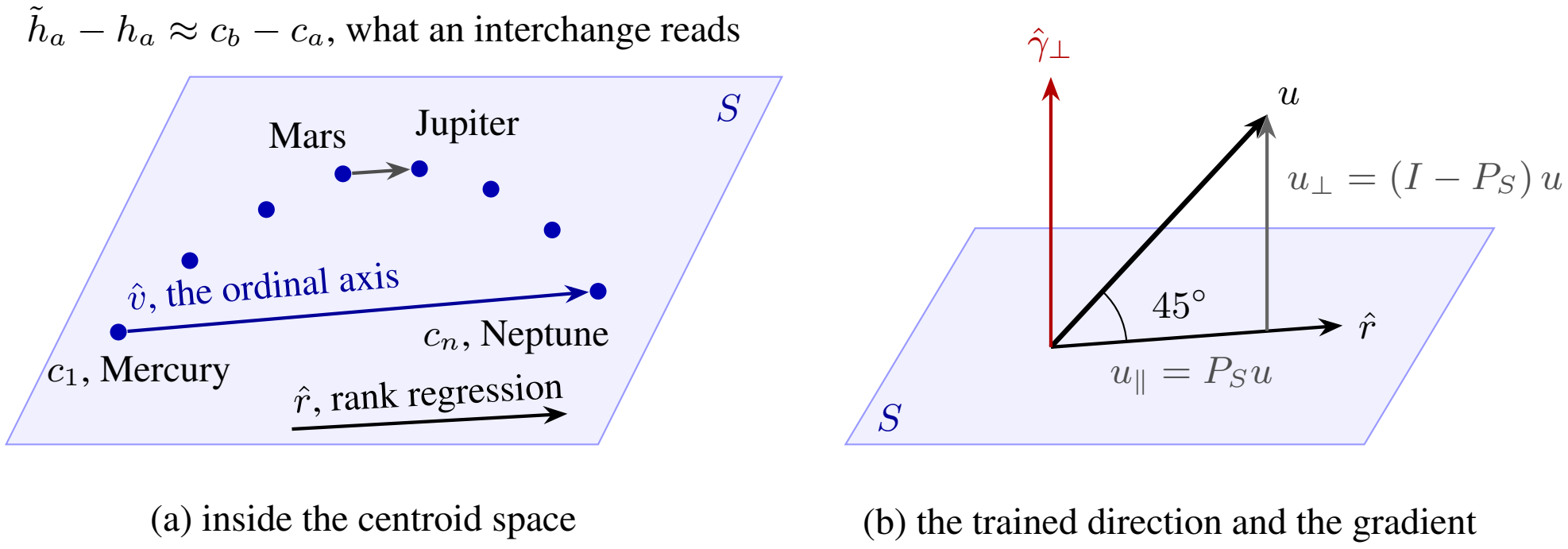
\begin{figure}[t]
\centering
\begin{tikzpicture}[every node/.style={font=\small},
  arr/.style={-{Stealth[length=2mm]}, thick},
  pt/.style={circle, fill=blue!70!black, inner sep=1.4pt}]
\begin{scope}[scale=0.85]
\fill[blue!6] (0.6,0) -- (6.4,0) -- (8.2,3.6) -- (2.4,3.6) -- cycle;
\draw[blue!40] (0.6,0) -- (6.4,0) -- (8.2,3.6) -- (2.4,3.6) -- cycle;
\node[blue!60!black, anchor=east] at (7.95,3.3) {$S$};
\foreach \x/\y/\n in {1.7/1.1/Mercury, 2.4/1.8/Venus, 3.15/2.3/Earth, 3.9/2.65/Mars, 4.65/2.7/Jupiter, 5.35/2.5/Saturn, 5.95/2.1/Uranus, 6.4/1.5/Neptune}
  {\node[pt] (\n) at (\x,\y) {};}
\node[anchor=north, inner sep=2pt] at (1.9,0.95) {$c_1$, Mercury};
\node[above left=1pt and -6pt of Mars] {Mars};
\node[above right=1pt and -6pt of Jupiter] {Jupiter};
\node[anchor=north east, inner sep=2pt] at (6.6,1.3) {$c_n$, Neptune};
\draw[arr, blue!60!black] (Mercury) -- (Neptune) node[pos=0.3, above, sloped] {$\vhat$, the ordinal axis};
\draw[arr, black] (3.4,0.15) -- (6.1,0.3) node[pos=0.5, above, sloped, inner sep=1.5pt] {$\hat r$, rank regression};
\draw[arr, black!70] (Mars) -- (Jupiter);
\node[anchor=south, align=center] at (4.3,3.72) {$\tilde h_a - h_a \approx c_b - c_a$, what an interchange reads};
\node[anchor=north] at (4.1,-0.45) {(a) inside the centroid space};
\end{scope}
\begin{scope}[xshift=7.5cm, scale=0.9]
\fill[blue!6] (0,0) -- (4.8,0) -- (6.0,2.0) -- (1.2,2.0) -- cycle;
\draw[blue!40] (0,0) -- (4.8,0) -- (6.0,2.0) -- (1.2,2.0) -- cycle;
\node[blue!60!black, anchor=west] at (0.15,0.25) {$S$};
\coordinate (O) at (1.9,0.9);
\coordinate (Ush) at (3.9,1.05);
\coordinate (U) at (3.9,3.05);
\draw[arr, black] (O) -- (4.6,1.1) node[right] {$\hat r$};
\draw[arr, very thick] (O) -- (U) node[above right=-2pt] {$u$};
\draw[dashed, black!60] (U) -- (Ush);
\node[anchor=north, black!70] at (3.2,0.95) {$u_{\parallel} = P_S u$};
\draw[arr, black!60] (Ush) -- (U);
\node[anchor=west, black!70] at (3.95,2.45) {$u_{\perp} = (I - P_S)\,u$};
\draw[arr, red!70!black] (O) -- (1.9,3.4) node[above] {$\hat\gamma_\perp$};
\draw (2.6,0.95) arc (4:46:0.7);
\node at (3.1,1.3) {$45^\circ$};
\node[anchor=north] at (3.0,-0.45) {(b) the trained direction and the gradient};
\end{scope}
\end{tikzpicture}
\caption{Figure~\ref{fig:split} with the rank direction $\hat r$ of Equation~\ref{eq:rankreg} added. (a) The rung centroids $c_i$ lie in the centroid space $S$ (shaded), here on an arc. Inside $S$ are the ordinal axis $\vhat$, from the first to the last centroid; the rank direction $\hat r$, the least-squares direction of the centroids on the rank (Equation~\ref{eq:rankreg}); and the difference between a trial and its mirror at an option token, which is what any interchange reads. (b) The trained direction $u$ leaves the plane. Its projection $u_{\parallel}$ lies along $\hat r$ and its remainder $u_{\perp}$ is orthogonal to every centroid difference. The gradient of the answer $\gamma$ is almost entirely outside $S$, and its outside part $\hat\gamma_\perp$ (red) points along $u_{\perp}$ (cosine $0.68$ to $0.81$). The activations do not vary along $u_{\perp}$, so it reads nothing, and the answer is most sensitive along it, so it is where a write acts.}
\label{fig:split_sm}
\end{figure}

The endpoint direction $\vhat$ is deliberately constructed from only the first and last rungs. If all rung centroids are available, a more complete estimate of the ordinal variation inside $S$ is the least-squares direction of the centroids on rank,
\begin{equation}
\label{eq:rankreg}
r
=
\sum_{i=1}^{n}
\left(i-\frac{n+1}{2}\right)
(c_i-\bar c),
\qquad
\hat r=\frac{r}{\lVert r\rVert}.
\end{equation}
Equivalently, $\hat r$ is the direction obtained by fitting each coordinate of the centroids linearly against rank. It is close to the endpoint direction, with median cosine similarities of $0.87$, $0.87$, and $0.84$ on Llama-3.1-8B, Mistral-7B, and Qwen2.5-32B. The in-span part of the trained direction is closer still to $\hat r$, with cosine similarities of $0.95$, $0.96$, and $0.93$, compared with $0.89$--$0.90$ for $\vhat$ (Figure~\ref{fig:split_sm}). This shows that $u_{\parallel}$ follows the ordinal variation of the centroids rather than some unrelated direction inside $S$. Unlike $\vhat$, however, $\hat r$ uses the ranks of all rungs and therefore cannot serve as the held-out representation test of Section~\ref{sec:read}; for that reason the main analysis continues to use the endpoint direction.

The out-of-span component can be supplied directly by the answer gradient. Combining the two parts gives the training-free construction of Equation~\ref{eq:construction},
\[
d_{\mathrm{end}} = \frac{\vhat+\hat\gamma_\perp} {\lVert\vhat+\hat\gamma_\perp\rVert}.
\]
On the held-out surface form this direction reverses $0.70$, $0.80$, and $0.70$ of correctly answered trials, compared with $0.32$, $0.36$, and $0.34$ for $\vhat$ alone. Replacing $\hat\gamma_\perp$ by a random out-of-span direction removes this gain. Using the rank direction instead,
\[
d_{\mathrm{rank}} = \frac{\hat r+\hat\gamma_\perp} {\lVert\hat r+\hat\gamma_\perp\rVert},
\]
raises the reversal rates further to $0.85$, $0.89$, and $0.85$. Thus, improving the estimate of the read direction helps, but the large gain over the purely in-span directions comes from adding the specific out-of-span direction supplied by the answer gradient.

The first-order model also explains why an optimized one-dimensional direction mixes the two components rather than choosing either one alone. Consider, for intuition, an in-span read direction $\hat r$ and the orthogonal write direction $\hat\gamma_\perp$, and let
\begin{equation}
\label{eq:readwrite_angle}
d(\theta)
=
\cos\theta\,\hat r
+
\sin\theta\,\hat\gamma_\perp .
\end{equation}
Because the rung difference lies inside $S$, the amount read along $d(\theta)$ scales approximately as $\cos\theta$. Because the answer is most sensitive along $\hat\gamma_\perp$, its sensitivity scales approximately as $\sin\theta$. In the idealised decomposition in which the read direction has negligible out-of-span sensitivity and $\hat\gamma_\perp$ carries no rung difference, Equation~\ref{eq:read_times_write} therefore predicts that the dominant cross-term scales as
\[
\cos\theta\,\sin\theta,
\]
which is zero at either extreme and maximal at $45^\circ$. In practice neither extreme is exactly zero: the answer is not entirely insensitive inside $S$, so $\vhat$ alone still reverses $0.32$ to $0.36$ of the correctly answered trials, and $\gamma$ is not entirely outside $S$. This gives a simple reason for the substantial norm that the trained direction places on each side of the centroid space.

A more general closed-form version of the same first-order calculation uses the trial activation differences together with their answer gradients. By Equation~\ref{eq:interchange_firstorder}, the first-order change of the answer towards the mirror's answer under an interchange along a unit direction $d$ is $d^\top M d$, with
\begin{equation}
\label{eq:closedform}
M=\frac{1}{2N}\sum_{t=1}^{N} s_t\sum_{o\in\{a,b\}}\big(x_{o,t}\,\nabla_{o,t}^{\top}+\nabla_{o,t}\,x_{o,t}^{\top}\big),
\qquad
d_{\mathrm{FO}}=\operatorname*{arg\,max}_{\lVert d\rVert=1} d^{\top}Md ,
\end{equation}
where $x_{o,t}=\tilde h_{o,t}-h_{o,t}$ is the difference between the mirror and the trial at option $o$, $\nabla_{o,t}$ the gradient of $L$ at that option, and $s_t$ the sign of the change of $L$ from the trial to its mirror, so that every trial counts in the direction of its mirror's answer. The maximiser $d_{\mathrm{FO}}$ is the leading eigenvector of $M$. Computed on the two fitting surface forms without optimizing an interchange, it has median cosine similarity $0.87$, $0.81$ and $0.73$ with $u$ and reverses $0.83$, $0.89$, and $0.68$ of held-out trials (Table~\ref{tab:das}). The trained direction can therefore be approximated closely from the quantities identified above: a direction that reads the ordinal variation of the rungs and a direction that efficiently writes to the downstream answer.

Together, these results explain why DAS substantially outperforms the endpoint axis without making it a better description of the natural representation. The endpoint direction isolates the ordinal coordinate using only the two extreme rungs, whereas the optimized direction combines such a readable coordinate with a direction chosen for its downstream causal leverage.

\begin{table}[h]
\centering
\small
\begin{tabular}{lccc}
\toprule
 & Llama-3.1-8B & Mistral-7B & Qwen2.5-32B \\
\midrule
ladders & 10 & 9 & 25 \\
\multicolumn{4}{l}{\emph{Share of correctly answered trials reversed on the held-out surface form, median over ladders}} \\
\quad trained direction & 0.97 & 1.00 & 1.00 \\
\quad rank over all rungs plus the gradient's out-of-span part & 0.85 & 0.89 & 0.85 \\
\quad closed-form optimum of the first-order model & 0.83 & 0.89 & 0.68 \\
\quad endpoint direction $\vhat$ plus the gradient's out-of-span part & 0.70 & 0.80 & 0.70 \\
\quad rank over all rungs & 0.40 & 0.54 & 0.48 \\
\quad rank inside four centroid components & 0.40 & 0.47 & 0.48 \\
\quad endpoint direction $\vhat$ & 0.32 & 0.36 & 0.34 \\
\quad gradient of the answer logits & 0.23 & 0.29 & 0.07 \\
\quad whitened endpoint direction & 0.13 & 0.14 & 0.06 \\
\quad rank over all rungs plus a random out-of-span direction & 0.08 & 0.16 & 0.07 \\
\quad $\vhat$ plus a random out-of-span direction & 0.07 & 0.10 & 0.01 \\
\quad random directions & 0.00 & 0.00 & 0.00 \\
\multicolumn{4}{l}{\emph{Geometry of the trained direction, median over ladders}} \\
\quad cosine between training starts & 0.99 & 0.99 & 0.95 \\
\quad cosine with $\vhat$ & 0.64 & 0.65 & 0.59 \\
\quad squared norm in four centroid components & 0.45 & 0.48 & 0.46 \\
\quad the same for $\vhat$ & 0.97 & 0.95 & 0.92 \\
\quad squared norm in the space of all rung centroids & 0.51 & 0.54 & 0.54 \\
\quad cosine of its in-span part with $\vhat$ & 0.89 & 0.89 & 0.90 \\
\quad cosine of its in-span part with the rank direction & 0.95 & 0.96 & 0.93 \\
\quad cosine of its out-of-span part with the gradient's & 0.80 & 0.81 & 0.68 \\
\bottomrule
\end{tabular}
\caption{The trained one-dimensional direction against directions obtained without training. The score is the share of the trials answered correctly before the intervention that the intervention reverses, as defined in Section~\ref{sec:swap}. The training-free directions are fitted on the two other surface forms. A random direction has $0.002$ of its squared norm in the centroid space $S$. The gradient's out-of-span part is the mean gradient of the answer logit difference at the option tokens, averaged over the two fitting forms, with its projection on the centroid space removed; a random out-of-span direction has cosine $0.01$ with the trained direction's.}
\label{tab:das}
\end{table}

\begin{table}[t]
\centering
\small
\setlength{\tabcolsep}{4pt}
\begin{tabular}{llccc}
\toprule
read along & write along & Llama-3.1-8B & Mistral-7B & Qwen2.5-32B \\
\midrule
\multicolumn{5}{l}{\emph{One direction, read and written (Equation~\ref{eq:interchange})}} \\
\quad $u$ & $u$ & 0.97 & 1.00 & 1.00 \\
\quad $\vhat$ & $\vhat$ & 0.32 & 0.36 & 0.34 \\
\quad $\hat\gamma$, the gradient itself & $\hat\gamma$ & 0.23 & 0.29 & 0.07 \\
\quad $(\vhat + \hat\gamma_\perp)/\sqrt2$, Equation~\ref{eq:construction} & the same & 0.70 & 0.80 & 0.70 \\
\quad $(\vhat + \hat n)/\sqrt2$ & the same & 0.07 & 0.10 & 0.01 \\
\quad random & random & 0.00 & 0.00 & 0.00 \\
\multicolumn{5}{l}{\emph{Read along $u$, write along $w$ (Equation~\ref{eq:readwrite})}} \\
\quad $u$ & $w = u_{\perp}$ & 0.87 & 0.93 & 0.98 \\
\quad $u$ & $w = u_{\parallel}$ & 0.09 & 0.15 & 0.06 \\
\quad $u$ & $w = u_{\parallel} + \lVert u_{\perp}\rVert\,\hat n$ & 0.17 & 0.17 & 0.05 \\
\quad $u$ & $w = \lVert u_{\perp}\rVert\,\hat n$ & 0.01 & 0.01 & 0.00 \\
\multicolumn{5}{l}{\emph{Every direction of $S$ at once}} \\
\quad $S$ & $S$ & 0.57 & 0.82 & 0.90 \\
\bottomrule
\end{tabular}
\caption{Share of the held-out trials answered correctly before the intervention that the intervention reverses (Section~\ref{sec:swap}), median over ladders, for each choice of what is read and what is written. Every direction is built on two surface forms from slot-1 centroids and scored on the third form. Hats denote unit vectors; $\hat n$ is a random unit direction outside $S$, averaged over two draws.}
\label{tab:readwrite}
\end{table}

\section{Ladders in Chinese}
\label{sec:app_chinese}

Our main experiments study ordered categorical knowledge using English prompts. It remains unclear whether the same ordinal geometry is present when models process other languages, and whether the corresponding representations occupy the same directions in activation space. This raises two questions. First, does an axis constructed from the endpoint categories also capture an order expressed in another language, and does exchanging its coordinate affect the model's comparisons? Second, if such an axis exists, is it aligned with the English axis for the same ladder, or does it contain language-specific components? A model could represent the same conceptual order in both languages without using exactly the same direction.

We investigate these questions in Chinese using Qwen2.5-32B and Llama-3.1-8B. We translate four ladders from the main experiments (planets, noble titles, units of liquid capacity and military ranks), together with the three comparison prompt forms (Table~\ref{tab:chinese_ladders}). For noble titles, we use the five ranks with Chinese counterparts. We also include two hierarchies specific to Chinese cultural contexts, imperial examination titles and age titles, to examine whether the effect extends beyond translated categories. The Chinese names also differ in how explicitly they convey rank. Several names share characters denoting their category, while the military ranks contain components that themselves indicate relative rank. These differences may affect the representations even when the underlying order is the same.

For each translated ladder, we construct endpoint axes independently from the Chinese and English prompts, using the intervention layer selected for the English ladder. We first test whether exchanging coordinates along the Chinese axis changes comparisons made in Chinese. We then repeat the intervention using the English axis, asking whether a direction recovered in one language can also influence comparisons in the other. The fixed English-selected layer allows us to compare the directions without selecting the intervention depth separately for Chinese. As in the main experiments, trials must satisfy the answer-probability retention criterion. Under this criterion, Qwen2.5-32B retains trials across the three prompt forms, whereas Llama-3.1-8B retains mainly the third form. In the other two forms it places part of the probability on the first character of an option's name instead of the option number, which leaves most trials just below the threshold (0.93 vs the 0.95 threshold). The results therefore rest on 34--154 trials per ladder on Qwen and 20--80 on Llama.

\begin{table}[H]
\centering
\small
\begin{tabular}{@{}lp{0.74\linewidth}@{}}
\toprule
Ladder & Rungs, lowest first \\
\midrule
Planets & \zh{水星、金星、地球、火星、木星、土星、天王星、海王星} \\
Noble titles & \zh{男爵、子爵、伯爵、侯爵、公爵} \\
Liquid capacity & \zh{滴、汤匙、液量盎司、杯子、品脱、夸脱、加仑、桶} \\
Military ranks & \zh{列兵、下士、中士、中尉、上尉、少校、上校、上将} \\
Imperial examinations & \zh{童生、秀才、举人、贡士、进士} \\
Age titles & \zh{小登、中登、老登、神登、上古神登、远古登尊、洪荒登祖} \\
\midrule
Form & Prompt \\
\midrule
A & \textit{question} / 1. \textit{a} / 2. \textit{b} / \zh{请直接回答序号即可。} / \zh{答案：}\textvisiblespace \\
B & \zh{问题：}\textit{question} / \zh{选项：} / 1. \textit{a} / 2. \textit{b} / \zh{请回答1或2。} / \zh{答案：}\textvisiblespace \\
C & \textit{question}\zh{选项1：}\textit{a}\zh{。选项2：}\textit{b}\zh{。答案是选项} \\
\midrule
Ladder & Question \\
\midrule
Planets & \zh{哪颗行星离太阳更远？} \\
Noble titles & \zh{哪个爵位的等级更高？} \\
Liquid capacity & \zh{哪个液体容量单位更大？} \\
Military ranks & \zh{哪名士兵的军衔更高？} \\
Imperial examinations & \zh{哪个科举头衔的等级更高？} \\
Age titles & \zh{哪个年龄称号代表的年龄更大？} \\
\bottomrule
\end{tabular}
\caption{The ladders and prompts in Chinese. The first four ladders are translations of English ladders of the paper, and the last two exist only in Chinese. In the prompt forms, \textit{question}, \textit{a} and \textit{b} stand for the question and the two options, a slash marks a line break and \textvisiblespace{} a space.}
\label{tab:chinese_ladders}
\end{table}

\begin{table}[H]
\centering
\small
\setlength{\tabcolsep}{5pt}
\begin{tabular}{@{}lcccc@{}}
\toprule
 & \multicolumn{2}{c}{Qwen2.5-32B} & \multicolumn{2}{c}{Llama-3.1-8B} \\
\cmidrule(lr){2-3}\cmidrule(l){4-5}
ladder & Chinese axis & English axis & Chinese axis & English axis \\
\midrule
Planets & 0.43 & 0.33 & 0.52 & 0.05 \\
Noble titles & 0.68 & 0.09 & 0.70 & 0.18 \\
Liquid capacity & 0.31 & 0.18 & 0.02 & 0.06 \\
Military ranks & 0.36 & 0.00 & 0.67 & 0.32 \\
\midrule
Imperial examinations & 0.52 & --- & 0.41 & --- \\
Age titles & 0.07 & --- & 0.16 & --- \\
\bottomrule
\end{tabular}
\caption{Share of the correctly answered trials that the coordinate exchange reverses in Chinese prompts, along the endpoint axis built from the Chinese prompts and along the one built from the English prompts of the same ladder, at the layer of the English ladder. The largest random direction reverses at most $0.02$ on Qwen2.5-32B and between $0.05$ and $0.24$ on Llama-3.1-8B, whose shares rest on fewer trials. The last two ladders exist only in Chinese, so they have no English axis; their layer is chosen on half of their own rung pairs and the share is measured on the other half, as in Section~\ref{sec:causality}, and their largest random directions reverse $0.00$ and $0.01$ on Qwen2.5-32B and $0.18$ and $0.12$ on Llama-3.1-8B.}
\label{tab:chinese}
\end{table}

Table~\ref{tab:chinese} shows that exchanging coordinates along the Chinese endpoint axis changes the models' comparisons across several translated ladders. On Qwen2.5-32B, the reversal share ranges from 0.31 to 0.68 across all four ladders, exceeding the random-direction controls. On Llama-3.1-8B, the exchange reverses 0.52--0.70 of correctly answered trials on planets, noble titles and military ranks, but has almost no effect for liquid capacity. Thus, the causal role of the ordinal axis is not restricted to English prompts, although its strength differs across models and hierarchies.

Having established that the Chinese endpoint axis influences comparisons, we next examine whether the English axis can produce similar effects in Chinese.  To do so, we keep the Chinese prompts and apply the same exchange along the axis built from the English prompts of the same ladder, at the same layer, so that the two options exchange their coordinates along the English direction. On Qwen2.5-32B, the English axis transfers substantially to comparisons of planets and liquid capacity, reversing 0.33 versus 0.43 and 0.18 versus 0.31 of trials, respectively, for the English and Chinese axes. Their cosine similarities are 0.92 and 0.75, and the component of the Chinese axis orthogonal to the English one has negligible causal effect. In contrast, the English axis has little effect for noble titles on either model, despite the two languages referring to corresponding ranks. This may reflect a difference between the Chinese nobility system and the British peerage, whose ranks are matched through translation rather than belonging to a single historical hierarchy. Military ranks also show limited transfer on Qwen, although the English axis retains part of the effect on Llama. These results suggest that the two languages can share a causally relevant ordinal direction, but that such alignment depends on the hierarchy rather than following automatically from translation.

Finally, the Chinese-only hierarchies allow us to test whether the effect also appears for orders without an English counterpart in our experiments. The imperial examination hierarchy yields reversal shares of 0.52 on Qwen2.5-32B and 0.41 on Llama-3.1-8B, above the corresponding random controls. The age-title hierarchy gives smaller effects, 0.07 and 0.16, respectively.  A weak effect is expected for this ladder, since these titles spread on Chinese social media after both models were released in 2024, so the models are unlikely to have learned them as an ordering. The effect that remains may come from the names themselves, whose first characters carry an order (\zh{小}, \zh{中}, \zh{老}: small, middle, old). Together, these experiments indicate that an endpoint-defined ordinal direction can influence comparisons expressed in Chinese, including for culturally specific hierarchies. However, the English and Chinese axes do not always have the same causal effect, suggesting that the representation of a given order can contain both shared and language-specific components, whose contributions vary across hierarchies.

\end{document}